\documentclass[journal]{IEEEtran}
\usepackage{amsmath,amssymb}
\usepackage{graphicx}
\usepackage{booktabs}
\usepackage{multirow}
\usepackage{array}
\usepackage[table]{xcolor}
\usepackage{cite}
\usepackage{xurl}
\usepackage[hidelinks]{hyperref}
\usepackage{tikz}
\usetikzlibrary{arrows.meta,positioning,fit,calc}

\newcommand{\R}{\mathbb{R}}
\newcommand{\E}{\mathbb{E}}

\hypersetup{pdftitle={EmbedKV: Scalable KV Cache Compression via Embedded Transform Coding},pdfauthor={Xiaobo Zhao, Peng Yuan Zhou, Daniel E. Lucani}}
\begin{document}
\title{EmbedKV: Scalable KV Cache Compression\\ via Embedded Transform Coding}
\author{Xiaobo Zhao, Peng Yuan Zhou, and~Daniel E. Lucani%
\thanks{The authors are with DIGIT, Department of Electrical and Computer Engineering, Aarhus University, Denmark (e-mail: \mbox{\nolinkurl{xiaobo.zhao@ece.au.dk}}, \mbox{\nolinkurl{pengyuan.zhou@ece.au.dk}}, \mbox{\nolinkurl{daniel.lucani@ece.au.dk}}).}%
\thanks{This work was supported by Innovation Fund Denmark through the Grand Solutions project Forever Bearing (Grant No. 4353-00017B).}}
\maketitle
\begin{abstract}
A key--value (KV) cache stored remotely must be sent over links whose bandwidth differs between requests. Entropy-coded KV codecs such as CacheGen and KVTC fix their rate at encoding, so serving several rates means storing several copies. EmbedKV is an embedded transform codec that encodes a KV cache once. It decorrelates the channels of all layers with a Karhunen--Lo\`eve transform, weights the distortion by the measured sensitivity, and entropy codes the coefficients as dead-zone bit planes on the GPU. The bit planes are ordered by rate--distortion slope as in JPEG\,2000, so the complete segments of any prefix decode to a lower-rate cache. On eight LongBench tasks with Qwen2.5-7B and Llama-3.1-8B, one stream is statistically indistinguishable from the BF16 score from 0.5\,bits per element (bpe, 32$\times$) and keeps 95\% of it at 0.13--0.24\,bpe (67--123$\times$). At 0.25\,bpe it scores 57.5 and 60.9, on par with KVTC at twice the rate (57.9 and 60.3 at 0.51 and 0.52\,bpe). On two vision--language models it is at most one point below BF16 at 0.25\,bpe on seven of eight model--dataset pairs. A 31.5k-token context reaches its first token in 0.09\,s at 10\,Gbit/s, versus 0.96\,s for recomputation.
\end{abstract}

\section{Introduction}\label{sec:intro}
\begin{figure*}[t]
\centering
\includegraphics[width=\textwidth]{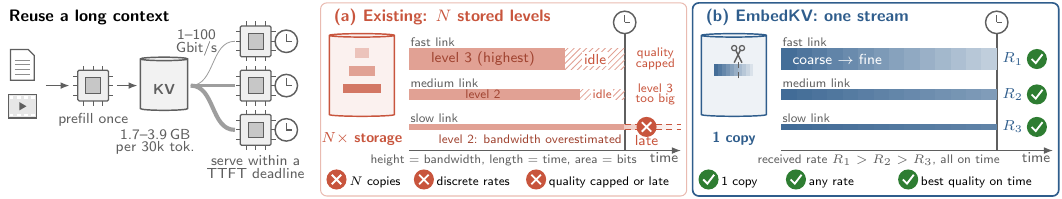}
\caption{Loading a stored KV cache within a TTFT deadline when every request sees a different link bandwidth. (a) Entropy-coded KV codecs store $N$ separately encoded levels and pick one from a bandwidth estimate. A fast link idles after the highest level, a medium link cannot fit the next level, and an overestimated link misses the deadline. (b) EmbedKV stores one embedded stream. Each link receives the prefix it can carry by the deadline ($R_1>R_2>R_3$), and a prefix needs only 2--4\% more bits than a code optimized for its rate.}
\label{fig:teaser}
\end{figure*}

\IEEEPARstart{M}{any} requests ask different questions about the same long context: a document collection behind a retrieval system, a code repository, the history of a conversation, or a video~\cite{lewis2020rag,gim2024promptcache,yao2025cacheblend}. On its first pass over the context, the \emph{prefill}, a large language model (LLM) or vision--language model (VLM) computes attention keys and values for every token at every layer, and this dominates the time to first token (TTFT). Storing this key--value (KV) cache lets later requests skip the prefill~\cite{cachegen,lmcache}. The cache, however, is large: 57\,KB per token for Qwen2.5-7B and 131\,KB for Llama-3.1-8B in bfloat16 (BF16), and a cache held on a storage tier or another machine must be sent to the serving GPU. For a 31.5k-token context on Qwen2.5-7B the BF16 cache takes 1808\,MB. At 10\,Gbit/s, loading it takes 1.46\,s and recomputing it 0.96\,s, so reusing the uncompressed cache is slower than recomputing it.

KV cache compression has mostly been treated as an in-memory problem~\cite{kivi,hooper2024kvquant}. A stored cache instead poses the problem that video streaming solves. A large, structured signal is encoded once, kept on a server, sent to many consumers over a network, and decoded once before use. Its consumer, the model, tolerates distortion as long as task accuracy is kept. Different requests have different bit budgets, and the bandwidth changes during a transfer. Video systems answer both with scalable (embedded) coding, in which one stored stream serves every rate~\cite{taubman2002jpeg2000,schwarz2007svc,li2001fgs}. Entropy-coded KV codecs answer them with separate encodings. CacheGen~\cite{cachegen} entropy codes quantized deltas to anchor tokens and stores every context chunk at several quantization levels, among which the sender chooses from the throughput of the previous chunk. KVTC~\cite{kvtc} adds a calibrated transform across layers, dynamic-programming bit allocation and entropy coding and reaches high compression, but fixes its rate at encoding time and keeps the most recent tokens uncompressed. KVCodec~\cite{kvcodec} maps the cache onto video frames for hardware HEVC encoders, again with one stream per operating point. Serving $N$ rates then means storing $N$ copies (Fig.~\ref{fig:teaser}a), and a level chosen from a past throughput estimate fails when the bandwidth drops. In our simulation of a 0.5\,s TTFT deadline at mean bandwidths of 1, 2 and 5\,Gbit/s, level switching with KVTC either keeps a safety margin and delivers 20--24\% less rate than an embedded stream, or misses 12--22\% of them. An embedded stream, cut when only its decoding time remains, misses no deadline in this simulation.

We propose EmbedKV, an embedded transform codec for KV caches. The encoder runs once after prefill and writes a single bitstream, and a request with a budget of $R$ bits per element (bpe) is served by its first $R\cdot N_{\mathrm{el}}$ bits (Fig.~\ref{fig:teaser}b). EmbedKV measures how much an error in each part of the cache changes the model's output and sends the bit planes of the transformed cache in the order of the weighted distortion that each removes per bit. The transform is a calibrated Karhunen--Lo\`eve transform (KLT) across the channels of all layers, applied to keys with the rotary position embedding (RoPE) removed. A discrete cosine transform (DCT) along the tokens splits each component into frequency bands that the allocator treats as separate units. The coefficients are coded as dead-zone bit planes with a closed-form Laplacian model and a GPU range asymmetric numeral system (rANS) coder~\cite{duda2013ans}, with segments ordered by post-compression rate--distortion (RD) optimization (PCRD-opt) as in JPEG\,2000~\cite{taubman2000ebcot}.

The contributions are:
\begin{enumerate}
\item \emph{Embedded cache coding.} We formulate the loading of stored KV caches as a scalable coding problem and present the first KV codec whose stream is entropy coded and ordered by rate--distortion slope across all layers, key and value tensors and heads. The receiver reconstructs a lower-rate cache from the complete segments of any prefix it has received. One stream serves every rate up to 4\,bpe, at 2--4\% more rate from 0.5 to 4\,bpe than codes optimized for each rate, and the sender streams it until the deadline without a bandwidth estimate. Seven fixed-rate KVTC encodings of the same context take 2.4$\times$ the storage of the embedded stream.
\item \emph{Rate allocation by measured sensitivity.} We allocate rate by the measured sensitivity of the model's output to errors in each layer's keys and values and in the tokens near the end of the prompt. The resulting recency bands replace the uncompressed token window of KVTC inside the embedded stream and save 39--46\% of the bits when the question is part of the cached prompt. When only the shared prefix is cached, they change the score by at most 0.3 points from 0.5\,bpe. A first-order attention model predicts the error of each attention output but allocates rate across layers wrongly, because it ignores how errors propagate through later layers.
\item \emph{Evaluation with real bitstreams.} We implement the codec on the GPU and evaluate it on text with four LLMs and on video and document images with two VLMs. On Qwen2.5-7B and Llama-3.1-8B with eight LongBench tasks~\cite{longbench}, one stream keeps 95\% of the BF16 score at 67--123$\times$ compression, and its 0.25\,bpe prefix scores 57.5 and 60.9, on par with KVTC, the strongest baseline, at twice the rate (57.9 and 60.3). On Qwen2.5-VL-7B and LLaVA-OneVision-7B, the 0.25\,bpe prefix (64$\times$) is at most one point below BF16 on seven of eight model--dataset pairs. Ablations attribute the largest transform gain to the cross-layer KLT, which we take from KVTC. Removing the DCT along the tokens changes the text score by at most 1.2 points at 0.25--1\,bpe and brings no significant gain on chart and video questions. A 31.5k-token context reaches its first token in 0.09\,s at 10\,Gbit/s (recomputing it takes 0.96\,s).
\end{enumerate}

\section{Related Work}\label{sec:related}

\begin{figure*}[t]
\centering
\includegraphics[width=\textwidth]{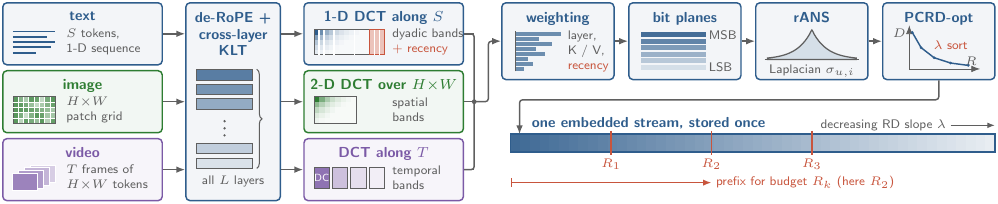}
\caption{Overview of EmbedKV. Keys are de-rotated, and keys and values are weighted by the measured sensitivity of the model and decorrelated by a KLT across the channels of all layers. A DCT along the tokens splits each component into frequency bands. The bit planes of all units are written once in order of decreasing RD slope, and a request with budget $R$ receives the prefix up to its cut.}
\label{fig:overview}
\end{figure*}

\subsection{KV Cache Compression}
\emph{Reducing the active cache.} Many methods shrink the KV cache that a GPU holds during decoding. Eviction methods keep only tokens that receive, or are predicted to receive, high attention, e.g., H2O~\cite{zhang2023h2o}, SnapKV~\cite{li2024snapkv} and PyramidKV~\cite{cai2024pyramidkv}. Attention sinks~\cite{xiao2024sink} show that the first tokens must be kept. Quantization methods store keys and values with few bits: KIVI~\cite{kivi} quantizes keys per channel and values per token with asymmetric 2-bit codes, and KVQuant~\cite{hooper2024kvquant} adds pre-RoPE key quantization and non-uniform levels. Low-rank methods such as Palu~\cite{chang2025palu} project keys and values onto learned subspaces. These methods target an attention kernel that reads the compressed cache directly, so they use fixed-length codes with a fixed bit width and no entropy coding. In VLMs, where most of the cache belongs to visual tokens, the redundancy of these tokens is usually removed by pruning them, e.g., FastV~\cite{chen2024fastv}. Both are complementary to coding: we code evicted caches in Section~\ref{sec:evict}, and for visual tokens we keep all of them and code them with the same stream. FreqKV~\cite{freqkv} applies a DCT along the tokens and keeps the low frequencies to extend the context window, and TACT-KV~\cite{tactkv} applies a three-dimensional DCT to the visual KV caches of volumetric medical images and allocates bits across frequency bins. In our codec the DCT along the tokens is a minor component (Section~\ref{sec:ablation}). AATC~\cite{aatc} allocates bits by the distortion of the attention output, the local criterion of Section~\ref{sec:weights}.

\emph{Coding the cache for storage and transmission.} When a cache is reused across requests, it is stored on a slower tier and loaded on demand, and the objective becomes the number of transmitted bytes and the decoding time. CacheGen~\cite{cachegen} exploits token locality by coding deltas to anchor tokens, quantizes layers with different precision, and uses a GPU arithmetic coder with per-channel distributions. It adapts to bandwidth changes by selecting, for each chunk of the context, one of several separately encoded quantization levels or falling back to recomputation. Prompt Cache~\cite{gim2024promptcache} and CacheBlend~\cite{yao2025cacheblend} reuse the caches of prompt segments across requests, and LMCache~\cite{lmcache} integrates such codecs into serving engines. KVTC~\cite{kvtc} applies one PCA over all layers and heads with RoPE removed from keys, allocates bits to principal components by dynamic programming, and entropy codes the result, reporting about 20$\times$ compression with small accuracy loss. KVCodec~\cite{kvcodec} arranges the cache as video frames and encodes them with hardware HEVC, storing one version per operating point. KVServe~\cite{kvserve} selects among compression profiles per request according to bandwidth and latency targets. AlignPred~\cite{alignpred} combines alignment rotations and predictive coding under an error bound for persistent storage. CacheGen, KVTC and KVCodec produce one rate per encoding. Three concurrent works store progressive codes. SAKURA~\cite{sakura} stores the SVD factors of the attention states of a diffusion transformer once, slices rank and bit-plane prefixes from them, and picks one profiled configuration per shard from a bandwidth estimate. ReadKV~\cite{readkv} stores each key and value as a progressive code and chooses per query how many of its bits to read from GPU memory. Lynx~\cite{lynx} splits each 8-bit code into a 4-bit anchor stream and a 4-bit residual stream, starts speculative decoding when the anchor arrives, and verifies the outputs after receiving the residual. All three store fixed-length codes. Our codec shares the delivery setting of CacheGen and the transform-coding view of KVTC, from which it takes the PCA across layers. KVTC uses a fixed quantizer per rate followed by a general-purpose compressor. We entropy code bit planes with a parametric model and order them by RD slope. One stream then serves all rates, a prefix decodes up to its last complete segment, and only the sinks stay in BF16.

\subsection{Scalable Transform Coding}
Transform coding with entropy-coded quantization indices underlies image and video standards from JPEG to H.264/AVC, HEVC and VVC~\cite{wiegand2003avc,sullivan2012hevc,bross2021vvc}, where the encoder chooses modes and quantizers by Lagrangian rate--distortion optimization~\cite{sullivan1998rdo,ortega1998rd}. Optimal bit allocation over a set of quantizers is the Lagrangian problem of Shoham and Gersho~\cite{shoham1988bitalloc}. Embedded coders order information so that every prefix of the stream is a good code: EZW~\cite{shapiro1993ezw} and SPIHT~\cite{said1996spiht} code wavelet coefficients bit plane by bit plane with zerotree structures, and EBCOT~\cite{taubman2000ebcot}, the core of JPEG\,2000~\cite{taubman2002jpeg2000}, codes independent code blocks into embedded bit-plane segments and forms the final stream by post-compression RD optimization over all segments. For video, MPEG-4 fine granularity scalability~\cite{li2001fgs} codes the enhancement-layer residual bit plane by bit plane, and the scalable extension of H.264/AVC~\cite{schwarz2007svc} supports temporal, spatial and quality layers. In EmbedKV the cache replaces the image, and the measured sensitivity of the model replaces the human visual system that motivates quantization matrices. The distortion criterion follows coding for machines~\cite{duan2020vcm}, which measures distortion by the accuracy of a downstream network. The consumer of a KV cache is the model, so we weight errors by the measured sensitivity of the model's output and evaluate all codecs by task accuracy.

\section{Proposed Codec}\label{sec:method}

\subsection{Setting and Overview}\label{sec:setting}
Consider a decoder-only transformer with $L$ layers. After the prefill of an $S$-token context, layer $l$ holds keys and values $X^{(l,c)}\in\R^{H\times S\times d}$, $c\in\{\mathrm{K},\mathrm{V}\}$, where $H$ is the number of key--value heads (grouped-query attention lets several query heads share one) and $d$ is the head dimension. The cache is stored in BF16, i.e., 16 bits per element. As in CacheGen~\cite{cachegen}, the cache is computed once, stored on a remote tier, and loaded over a network whenever a request reuses the same context. Loading replaces the prefill and is worthwhile when transmission and decoding are faster than recomputation.

The available bandwidth and the tolerated loss differ across requests, so a single stored rate is a poor fit. We therefore require an \emph{embedded} representation. The encoder runs once and writes one bitstream. For any budget of $R$ bits per KV element, the sender transmits a prefix of that stream, and at 0.5--4\,bpe the prefix needs only 2--4\% more bits than a code optimized for $R$ (Section~\ref{sec:embedded}). Rates are always reported in bits per element (bpe) and include the side information, the sink tokens and the segment headers (Section~\ref{sec:setup}), so $16/R$ is the compression ratio with respect to BF16.

Fig.~\ref{fig:overview} summarizes the encoder. Keys and values pass through a calibrated Karhunen--Lo\`eve transform (KLT) across the $LHd$ channels that a token has in all layers and heads, followed by a discrete cosine transform (DCT) along the token axis that defines the frequency bands of the coding units (Section~\ref{sec:transform}). Channels are first weighted by a measured importance (Section~\ref{sec:weights}). The coefficients are quantized by a dead-zone quantizer whose bit planes are coded from the top plane down with a Laplacian probability model and a GPU entropy coder (Section~\ref{sec:coding}), and the segments are ordered by post-compression rate--distortion optimization (Section~\ref{sec:pcrd}).

\subsection{Decorrelating Transform}\label{sec:transform}
\emph{Attention sinks.} The first $s_0=4$ tokens receive a large share of attention~\cite{xiao2024sink} and have atypical statistics. They are sent in BF16 and excluded from the transform.

\emph{Cross-layer channel KLT.} Rotary position embedding (RoPE)~\cite{su2024rope} rotates each key channel pair by a position-dependent angle, which makes the second-order statistics of post-RoPE keys position dependent. Keys are therefore de-rotated, $\tilde k_t=\mathcal{R}_t^{-1}k_t$, with the model's own frequencies (including scaled and multimodal variants), and re-rotated after decoding. Values are used as they are. The caches of different layers are strongly correlated, because every layer reads the same residual stream. KVTC~\cite{kvtc} exploits this with a single PCA over all layers, and we adopt this choice. Let $x_t\in\R^{p}$, $p=LHd$, concatenate the (de-rotated) keys, or the values, of token $t$ over all layers and heads, each channel multiplied by the square root of its distortion weight (Section~\ref{sec:weights}). A mean $\mu$ and covariance $C=\E[(x-\mu)(x-\mu)^\top]$ are estimated offline on eight calibration contexts, and $C=U\Lambda U^\top$ gives the KLT $y_t=U^\top(x_t-\mu)$ with components in decreasing variance. The text experiments use one basis for the keys and one for the values of each model ($p=14{,}336$ for Qwen2.5-7B and $32{,}768$ for Llama-3.1-8B), and the visual experiments one pair per model and dataset. It is shared by encoder and decoder, costs no rate, and is applied as one matrix product per tensor type. The $p$ components are regrouped into $G=LH$ ``pseudo-heads'' of $d$ components, in decreasing variance. Like the color transform in image coding, the KLT removes the linear redundancy among channels and concentrates the energy in few components. Section~\ref{sec:ablation} compares it with a KLT per layer, whose basis has $L\times$ fewer entries but leaves the redundancy between layers in the signal.

\emph{Token-axis DCT.} Adjacent tokens of a context have correlated cache vectors. Along the token axis, each channel is split into pages of $P=512$ tokens, and each page is transformed by an orthonormal DCT-II~\cite{ahmed1974dct}. A final partial page of $r<P$ tokens uses a DCT of length $r$. Pages bound the transform cost. We keep the token DCT by default to form the frequency bands of the coding units, and its BD-rate effect is $-8.2\%$ on Qwen and $+7.9\%$ on Llama (Table~\ref{tab:bd}). DCT frequency $k$ of a full page is assigned to the dyadic band $j(k)=\lceil\log_2(k+1)\rceil$, i.e., bands $\{0\},\{1\},\{2,3\},\{4,\dots,7\},\dots,\{256,\dots,511\}$. Frequency $k$ of a partial page is mapped to band $j(\lfloor kP/r\rfloor)$. A coding \emph{unit} $u=(c,g,j)$ collects all coefficients of band $j$ of pseudo-head $g$ of tensor type $c\in\{\mathrm K,\mathrm V\}$ over all pages and the $d$ components. Since both transforms are orthonormal, squared error in the coefficient domain equals the weighted squared error of the reconstructed cache. For visual tokens, the DCT follows their geometry. The tokens of a video are reordered so that the DCT runs along the time axis of each spatial position (``temporal''), and the $n_1\times n_2$ grid of an image is transformed by a separable two-dimensional DCT, with dyadic bands defined on the normalized frequency $\max(k_1/n_1,k_2/n_2)$ (``2-D''). Text tokens before the visual tokens keep the page DCT, and the text after them forms a recency band (Section~\ref{sec:weights}).

\subsection{Model-Aware Distortion}\label{sec:weights}
Uniform squared error is a poor proxy for the effect of a KV error on the model, much as the pixel mean squared error (MSE) is a poor proxy for perceived quality. A distortion weight per coefficient acts as a quantization matrix. With $w$ the weight of a channel, the codec transforms and quantizes $\sqrt{w}\,x$ under plain squared error, and the rate allocator of Section~\ref{sec:pcrd} then trades bits between keys and values and across heads and layers in a common unit.

\emph{Local attention model.} For a query head $\eta$ that reads KV head $h$, with query $q$, attention weights $a_t=\mathrm{softmax}_t(q^\top k_t/\sqrt d)$, output $o=\sum_t a_tv_t$, and output projection $W_o^\eta$, a value error $\delta v_t$ changes the projected output by $W_o^\eta\sum_t a_t\delta v_t$, and a key error $\delta k_t$ changes logit $t$ by $q^\top\delta k_t/\sqrt d$ and, through the softmax Jacobian, the projected output by $W_o^\eta\sum_t a_t (q^\top\delta k_t/\sqrt d)(v_t-o)$. For uncorrelated zero-mean errors across tokens and channels, the expected squared change of the projected output is a sum of squared channel errors weighted by $a_t^2$ and by channel weights, which we aggregate over the query heads that share KV head $h$:
\begin{align}
w_{\mathrm V}[i] &= \textstyle\sum_{\eta\to h}\|W_o^\eta[:,i]\|^2,\label{eq:wv}\\
w_{\mathrm K}[i] &= \textstyle\sum_{\eta\to h}\frac{\E[q_i^2]}{d}\sum_{i'}\|W_o^\eta[:,i']\|^2\,\mathrm{Var}_t(v_{t,i'}),\label{eq:wk}
\end{align}
where $i$ indexes the $d$ channels of the head, $\E[q_i^2]$ is taken over the last queries of calibration prompts, $o$ is approximated by the mean value, and the value channels are treated as uncorrelated. This measure predicts the attention-output error of a layer well (Section~\ref{sec:distortion}), but it is local. It ignores how later layers propagate and amplify an output error and how much a layer matters for the final prediction.

\emph{Measured end-to-end sensitivity.} We therefore measure the sensitivity of the model's output to the error in each stored tensor directly. For a calibration prompt, the cache of the prompt is computed, the model's greedy answer is generated from it, and white Gaussian noise of energy $\epsilon\,\E[x^2]$ ($\epsilon=0.01$) is added to one tensor $\tau=(l,\mathrm K|\mathrm V)$ at a time. The sensitivity
\begin{equation}
s_\tau=\frac{\E\big[\mathrm{KL}\big(p(\cdot\,|\,\text{clean})\,\|\,p(\cdot\,|\,\text{noisy})\big)\big]}{\E[\delta x^2]}\label{eq:sens}
\end{equation}
is the Kullback--Leibler (KL) divergence of the next-token distributions over the answer positions per unit of squared error, i.e., the local slope of the task-relevant distortion with respect to the codec's squared error. It is averaged geometrically over calibration prompts and normalized to mean one. The codec uses $w_\tau=s_\tau^{\gamma}$ for all coefficients of tensor $\tau$, with $\gamma=1/2$. The sensitivities span about four orders of magnitude across layers, and the full exponent lets a few tensors (typically the keys of the first layer) take most of the rate, while the square root keeps their order but tempers the extremes. Calibration costs $2L$ forward passes of the answer per prompt and is done once per model on prompts that are not evaluated. For VLMs it is done on held-out questions of each dataset.

\emph{Recency.} The sensitivity also depends on where a token sits in the context. Repeating the measurement of \eqref{eq:sens} with noise restricted to the tokens at a given distance from the end of the prefix (in the weighted domain, sink tokens excluded, KL divided by the injected noise energy) shows a smooth decay. Relative to tokens more than 2048 positions from the end, the last 32 tokens are about 450$\times$ (Qwen2.5-7B) and 520$\times$ (Llama-3.1-8B) more sensitive per unit of squared error. Tokens 64--128 positions back are 112$\times$ and 13$\times$ more sensitive, and tokens 256--512 positions back still 28$\times$ and 7$\times$. KVTC accounts for this effect by a hard rule, leaving the last 128 tokens uncompressed, which spends 16 bits per element inside the window and treats everything outside alike. EmbedKV instead weights these tokens. The last 512 tokens are split into three \emph{recency bands}: the last 32 tokens, the 96 before them, and the 384 before those. Each band is coded as a separate subband without token transform and with the weight $\tilde w=r_\beta^{\gamma}$ on top of $w_\tau$. Here $r_\beta$ is the geometric mean of the measured relative sensitivity over band $\beta$. The weights $\tilde w$ are about 21, 12 and 6 for Qwen. For a visual prompt, the text after the visual tokens forms a single recency band. The allocator of Section~\ref{sec:pcrd} then decides how many bit planes each band receives at each rate. A hard window is the limiting case of an infinite weight.

The weights enter the codec through the scaling of the channels before the KLT, and the decoder divides the reconstructed channels by $\sqrt{w}$. For de-rotated keys, a channel weight is first averaged over each RoPE channel pair, because the rotation mixes the two channels of a pair. The weights are shared by encoder and decoder and cost no rate. Unless stated otherwise, the codec uses the measured sensitivity. Section~\ref{sec:weightexp} compares it with the attention model and plain squared error.

\subsection{Embedded Quantization and Entropy Coding}\label{sec:coding}
\emph{Dead-zone quantizer and bit planes.} Let $z=\sqrt{\tilde w}\,y$ be a transform coefficient $y$ scaled by the recency weight $\tilde w$ of its band ($\tilde w=1$ outside the recency bands) and $\Delta_0=2^{-10}$ the finest step. Its magnitude index $m=\lfloor|z|/\Delta_0\rfloor$ is written in binary and coded bit plane by bit plane from the top plane $b_u^{\max}=\lfloor\log_2\max_{z\in u}m\rfloor$ of its unit downwards. Stopping after plane $b$ yields the dead-zone uniform quantizer with step $\Delta_b=2^b\Delta_0$ and a dead zone of width $2\Delta_b$ around zero. Every additional plane halves the step. All rates share one set of quantization indices, which makes the stream embedded~\cite{shapiro1993ezw,said1996spiht,taubman2000ebcot}. At most 20 planes per unit are coded, and $b_u^{\max}$ is sent with 6 bits per unit.

\emph{Probability model.} Within plane $b$, a coefficient that is still insignificant ($m<2\Delta_b/\Delta_0$) codes a significance bit, followed by its sign (1 bit) when it becomes significant. An already significant coefficient codes a refinement bit. We model $z$ in component $i$ of unit $u$ as Laplacian with mean absolute value $\sigma_{u,i}$, which is computed by the encoder and sent as side information, quantized to the nearest power of $\sqrt2$ (6 bits). With $T=\Delta_b$ and $\alpha=e^{-T/\sigma}$, the probabilities are
\begin{gather}
P(\text{significant}\mid |z|<2T) = \frac{\alpha-\alpha^2}{1-\alpha^2},\\
P(\text{lower half}\mid z\ \text{in an interval of width }2T) = \frac{1-\alpha}{1-\alpha^2}.
\end{gather}
The model needs no adaptation and depends only on data the decoder already has, so all units of a bit plane can be decoded in parallel. The estimate $-\log_2 p$ of each binary decision is used by the rate allocator. A real range coder~\cite{witten1987arith} on these probabilities stays within 0.02\% of the estimate in our tests.

\emph{GPU coder.} For storage and timing we code the planes with a binary rANS coder~\cite{duda2013ans} in CUDA. A coded plane of a unit is split into lanes of 2048 to 8192 coefficients. One thread codes a lane with a 32-bit state and 16-bit probabilities that depend only on the decoder-side state, and the decoder processes all lanes of one plane index in one kernel launch. Every lane carries its byte length (16 bits) and ends with a 32-bit state flush. These fields add 1--4\% to the rate (Section~\ref{sec:latency}). After the header, the receiver decodes all complete segments of a received prefix, and rANS decoding recovers the same coefficient indices as the simulation.

\emph{Reconstruction.} A coefficient with magnitude index $m_b$ after its last received plane $b$ is reconstructed as $\mathrm{sign}(z)\,(m_b\Delta_b+\delta)/\sqrt{\tilde w}$, where $\delta=\sigma-\Delta_b/(e^{\Delta_b/\sigma}-1)$, clipped to $[0,\Delta_b/2]$, is the centroid of the Laplacian over the quantization interval. Coefficients still in the dead zone are set to zero. The inverse KLT, inverse DCT and re-rotation then give the cache. The two transforms act on different axes and commute, and the KLT is inverted first (Section~\ref{sec:latency}).

\subsection{Post-Compression Rate--Distortion Optimization}\label{sec:pcrd}
During encoding, every unit $u$ records the rate $R_u(n)$ and weighted distortion $D_u(n)$ after its first $n$ planes, for $n=0,1,\dots$, with $D_u(0)=\sum_{z\in u}z^2$. As in JPEG\,2000~\cite{taubman2000ebcot}, the points $(R_u(n),D_u(n))$ are reduced to their lower convex hull, and the planes between two consecutive hull points form a \emph{segment} with slope $\lambda=-\Delta D/\Delta R$. All segments of all units are sorted by decreasing slope and written in that order. The header of a segment (unit index and plane count) costs 18 bits. Because slopes along each hull decrease, every prefix of the sorted list is a valid truncation, and a budget $R$ is served by the longest prefix that fits it. A prefix that ends at a segment boundary holds all segments with slope above a threshold $\lambda$, which for its rate $R$ is the Lagrangian solution of
\begin{equation}
\min_{\{n_u\}}\ \sum_u D_u(n_u)\quad\text{s.t.}\quad \sum_u R_u(n_u)\le R\cdot N_{\mathrm{el}}-R_{\mathrm{side}},
\end{equation}
over the hull points~\cite{shoham1988bitalloc,ortega1998rd}, with $N_{\mathrm{el}}$ the number of cache elements and $R_{\mathrm{side}}$ the bits of the sink tokens, scales and headers. The slope order allocates bits across layers, K and V, heads and frequency bands at once. The cut position alone determines the rate, and a new budget needs no re-encoding.

\subsection{Complexity}\label{sec:complexity}
Encoding costs one KLT ($O(SL^2H^2d^2)$ per tensor type), one DCT per page ($O(SPLHd)$), and at most 20 passes over the coefficients for the RD table and entropy coding. Decoding a prefix costs one rANS pass per received plane, the reconstruction, and the inverse transforms.

\section{Experiments}\label{sec:experiments}

\subsection{Setup}\label{sec:setup}
\emph{Text models and data.} We use Qwen2.5-7B-Instruct (28 layers, 4 KV heads, $d=128$) and Llama-3.1-8B-Instruct (32 layers, 8 KV heads, $d=128$) in BF16 with their official chat templates, and, to check scaling, Qwen2.5-14B-Instruct (48 layers, 8 KV heads), and eight LongBench~\cite{longbench} tasks. Six of them cover single- and multi-document QA, summarization, few-shot QA, retrieval and code completion: Qasper, HotpotQA, GovReport, TriviaQA, PassageRetrieval-en and LCC. 2WikiMQA and MultiFieldQA-en, which also provide the calibration prompts, are evaluated without those samples. Contexts are truncated in the middle to 31.5k tokens as in LongBench. Each sample is prefilled once, the cache is compressed and decompressed by each method, and the answer is generated greedily from the reconstructed cache with the task's LongBench output length and metric. The question is part of the cached context. We cache all prompt tokens except the last and process the last token on the reconstructed cache to obtain the first answer logits. The uncompressed cache (``BF16'') is the reference. Section~\ref{sec:shared} covers the case in which only the shared prefix is cached.

\emph{Sample sets.} We use three sample sets. LB-8 contains the first 100 samples of each of the eight tasks (96 for the two calibration tasks). LB-8/50 contains 50 samples of each of the eight tasks and LB-6/50 50 samples of each of the six test tasks. Each comparison within a table or a paragraph uses the same samples for all methods. Significance is tested by a paired bootstrap over samples, stratified by task (95\%).

\emph{Vision models and data.} We evaluate two VLMs with different visual front ends and position encodings: Qwen2.5-VL-7B-Instruct ($2\times2$ token merge, multimodal RoPE) and LLaVA-OneVision-7B~\cite{li2024llavaov} (any-resolution tiles, 1-D RoPE). EmbedKV uses the temporal DCT on video and the 2-D DCT on images (Section~\ref{sec:transform}). The datasets are TempCompass~\cite{liu2024tempcompass} and NExT-QA~\cite{xiao2021nextqa} (500 multiple-choice video questions each, 16 frames), DocVQA~\cite{mathew2021docvqa} (ANLS) and ChartQA~\cite{masry2022chartqa} (relaxed accuracy), with 200 questions each.

\emph{Rate accounting.} All rates are in bits per element (bpe) of the whole cache. For EmbedKV the rate counts the BF16 sink tokens, the 6-bit scales and top-plane indices, the 18-bit header of every transmitted segment and, for the real bitstreams of Section~\ref{sec:latency}, the 16-bit lane lengths and 32-bit rANS state flushes. The accuracy experiments use the rate of the probability model. For CacheGen the rate is the size of its serialized output (arithmetic-coded symbols, CDF tables and scales) divided by the number of elements. KIVI stores per-group FP16 scale and zero point, which adds 1\,bpe to its nominal bit width. For KVCodec the rate is the size of the HEVC bitstreams plus the scales, offsets and sink tokens.

\emph{Baselines.} \emph{CacheGen}~\cite{cachegen}: we call the released encoder and decoder on our caches. We use the three Mistral-7B levels of the CacheGen release, transfer its layer-group rule to Qwen and Llama, and sweep the numbers of quantization bins over five levels, the three native levels 1--3 and two coarser levels (a, b) that reach lower rates. On Qwen2.5-7B the released quantizer scores below 40 on average even at its finest level (3.1\,bpe), because it scales each token by one absolute maximum over all channels and Qwen's keys contain a few large bias channels that hold about half of the energy. On Qwen we therefore subtract the per-channel mean and divide by the per-channel maximum (16 bits each, counted in the rate) before its quantizer, which raises its score to 58.8 at 3.0\,bpe (Table~\ref{tab:main}). Llama and Mistral use the unmodified quantizer.

\emph{KVTC}~\cite{kvtc}: we reimplemented KVTC from the paper. A PCA over the concatenated channels of all layers and heads is computed separately for keys (with RoPE undone) and values on the same calibration contexts as our KLT. The components are quantized uniformly in groups of 1 to 1024 with 16-bit shifts and scales, with bits allocated by dynamic programming for each target rate, and compressed with DEFLATE. Four sink tokens and the last 128 tokens stay uncompressed. We count all bits, including this window, whereas the KVTC paper reports compression ratios for the compressed tokens only. We also report KVTC without the window.

\emph{KVCodec}~\cite{kvcodec} codes the cache as video with a standard codec. We reimplemented its layout. Chunks of three consecutive layers form the three planes of a 4:4:4 frame, each token's channels form an 8-row tile, and consecutive tokens occupy the same tile position in consecutive frames, so that HEVC inter prediction exploits the similarity of neighbouring tokens. The frames are coded with x265 in lossless mode. KVCodec quantizes as CacheGen, whose quantizer fails on Qwen. We use the KIVI axes (per-channel keys, per-token values) at $b\in\{2,\dots,6\}$ bits, with four BF16 sink tokens.

\emph{KIVI and JPEG\,2000.} KIVI~\cite{kivi} quantizes keys per channel and values per token asymmetrically with group size 32 at 2, 3 and 4 bits, applied to all tokens, without its full-precision residual buffer. For JPEG\,2000, each layer's keys and values form a 16-bit grayscale image (tokens $\times$ channels, each channel centered and scaled by its maximum) that is coded with OpenJPEG (9/7 wavelet, PCRD rate control at one PSNR target for the whole cache), with sink tokens in BF16.

\emph{Implementation.} The KLT bases and the distortion weights (sensitivities and attention-model weights) of the LLMs are calibrated once per model on four samples each of 2WikiMQA and MultiFieldQA-en, which are excluded from the evaluation. For the VLMs they are calibrated on eight held-out questions per dataset, and keys are de-rotated with each model's positions. The KLT and the attention-model weights take a few seconds and the sensitivities 101\,s for the 14B model. All experiments run on a single NVIDIA B200 GPU.

\subsection{Rate--Accuracy on Text}\label{sec:ra}
\begin{figure*}[t]
\centering
\includegraphics[width=0.73\textwidth]{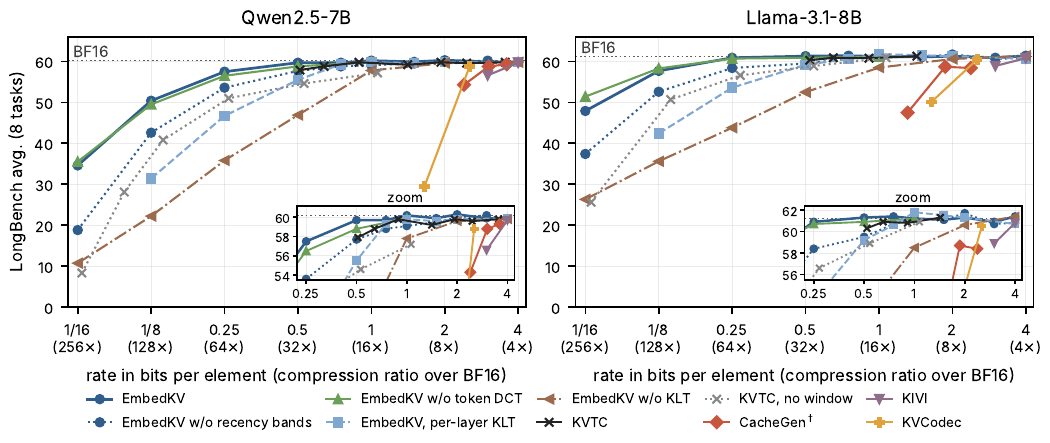}
\caption{Average LongBench score on LB-8 versus rate, with a zoom on 0.25--4\,bpe. Each EmbedKV curve comes from one embedded stream per context, truncated at each rate. Baselines are shown at the rates that their settings produce. $^\dagger$CacheGen uses per-channel normalization on Qwen2.5-7B (Section~\ref{sec:setup}).}
\label{fig:rd}
\end{figure*}
\begin{table}[t]
\centering
\caption{Bj{\o}ntegaard delta rate of EmbedKV relative to each method (negative: EmbedKV needs fewer bits at equal score) and rate in bpe that reaches 95\% of the BF16 score (LB-8). The BD-rate relative to KVTC covers scores of 57.9--59.8 (Qwen) and 60.3--61.3 (Llama). $^\ddagger$Upper bound (lowest measured point).}
\label{tab:bd}
\setlength{\tabcolsep}{4pt}
\footnotesize
\begin{tabular}{lcccc}
\toprule
 & \multicolumn{2}{c}{Qwen2.5-7B} & \multicolumn{2}{c}{Llama-3.1-8B} \\
 & BD-rate & $R_{95\%}$ & BD-rate & $R_{95\%}$ \\
\midrule
EmbedKV & -- & 0.24 & -- & 0.13 \\
\midrule
KVTC & $-46.5\%$ & 0.51$^\ddagger$ & $-62.0\%$ & 0.52$^\ddagger$ \\
KVTC, no window & $-53.0\%$ & 1.06 & $-60.3\%$ & 0.42 \\
CacheGen & $-91.2\%^\dagger$ & 2.63$^\dagger$ & $-94.7\%$ & 1.84 \\
KIVI & $-91.4\%$ & 3.17 & $-94.9\%$ & 3.00$^\ddagger$ \\
KVCodec & $-94.9\%$ & 2.47 & $-95.1\%$ & 2.29 \\
\midrule
\multicolumn{5}{l}{\emph{EmbedKV variants (Section~\ref{sec:ablation})}} \\
w/o recency bands & $-39.3\%$ & 0.44 & $-45.5\%$ & 0.24 \\
w/o token DCT & $-8.2\%$ & 0.29 & $+7.9\%$ & 0.12 \\
per-layer KLT & $-59.3\%$ & 0.57 & $-66.8\%$ & 0.42 \\
w/o KLT & $-77.5\%$ & 0.93 & $-85.4\%$ & 0.94 \\
\bottomrule
\multicolumn{5}{l}{\footnotesize $^\dagger$With per-channel normalization.}
\end{tabular}
\end{table}
\begin{table*}[t]
\centering
\caption{Per-task LongBench scores at selected rates (LB-8). The shaded EmbedKV rows are prefixes of one stream. Each baseline is shown at two selected operating points.}
\label{tab:main}
\setlength{\tabcolsep}{5pt}\footnotesize
\begin{tabular}{lrr@{\hskip 9pt}cccccccc@{\hskip 9pt}cr}
\toprule
 & \multicolumn{2}{c}{Rate} & \multicolumn{8}{c}{Task} & & \\
\cmidrule(lr){2-3}\cmidrule(lr){4-11}
Method & bpe & ratio & Qasper & HotpotQA & 2WikiMQA & MF-en & GovReport & TriviaQA & PRe & LCC & Avg. & $\Delta$ \\
\midrule
\multicolumn{13}{c}{\emph{Qwen2.5-7B}} \\
\midrule
BF16 & 16 & 1$\times$ & 43.7 & 56.5 & 49.3 & 50.9 & 33.9 & 85.3 & 100 & 61.8 & 60.2 & -- \\
\addlinespace[2pt]
\rowcolor{black!10} \textbf{EmbedKV} & \textbf{0.25} & \textbf{64$\times$} & 39.9 & 54.4 & 48.7 & 49.6 & 31.4 & 86.7 & 100 & 49.5 & \textbf{57.5} & $-2.7$ \\
\rowcolor{black!10} \textbf{EmbedKV} & \textbf{0.5} & \textbf{32$\times$} & 44.4 & 56.0 & 49.3 & 50.7 & 32.5 & 87.8 & 99.0 & 57.9 & \textbf{59.7} & $-0.5$ \\
\rowcolor{black!10} \textbf{EmbedKV} & \textbf{1} & \textbf{16$\times$} & 43.7 & 57.7 & 48.7 & 50.3 & 33.4 & 87.8 & 100 & 60.0 & \textbf{60.2} & $0.0$ \\
\addlinespace[2pt]
KVTC & 0.51 & 31$\times$ & 40.8 & 54.4 & 47.8 & 50.4 & 29.5 & 85.3 & 100 & 54.6 & 57.9 & $-2.3$ \\
KVTC & 0.89 & 18$\times$ & 43.2 & 56.7 & 46.1 & 51.1 & 33.0 & 86.9 & 100 & 61.5 & 59.8 & $-0.4$ \\
CacheGen$^\dagger$ & 2.40 & 6.7$\times$ & 39.0 & 46.8 & 40.1 & 45.5 & 33.9 & 82.7 & 91.0 & 55.3 & 54.3 & $-5.9$ \\
CacheGen$^\dagger$ & 3.03 & 5.3$\times$ & 42.0 & 51.3 & 45.2 & 52.6 & 35.2 & 87.0 & 99.0 & 58.1 & 58.8 & $-1.4$ \\
KVCodec & 1.65 & 9.7$\times$ & 28.3 & 13.6 & 21.6 & 27.6 & 18.2 & 51.3 & 31.5 & 42.7 & 29.4 & $-30.8$ \\
KVCodec & 2.53 & 6.3$\times$ & 44.1 & 53.5 & 46.7 & 49.3 & 33.2 & 84.4 & 98.0 & 61.3 & 58.8 & $-1.4$ \\
KIVI-2 & 3.00 & 5.3$\times$ & 44.7 & 52.4 & 41.8 & 51.6 & 33.0 & 82.6 & 93.0 & 53.6 & 56.6 & $-3.6$ \\
KIVI-3 & 4.00 & 4$\times$ & 43.0 & 56.1 & 48.5 & 50.8 & 33.8 & 88.1 & 100 & 56.9 & 59.7 & $-0.5$ \\
\midrule
\multicolumn{13}{c}{\emph{Llama-3.1-8B}} \\
\midrule
BF16 & 16 & 1$\times$ & 42.4 & 54.9 & 50.6 & 55.8 & 34.5 & 90.3 & 99.0 & 61.8 & 61.2 & -- \\
\addlinespace[2pt]
\rowcolor{black!10} \textbf{EmbedKV} & \textbf{0.25} & \textbf{64$\times$} & 43.8 & 55.2 & 47.9 & 55.2 & 32.8 & 88.6 & 100 & 63.8 & \textbf{60.9} & $-0.3$ \\
\rowcolor{black!10} \textbf{EmbedKV} & \textbf{0.5} & \textbf{32$\times$} & 42.0 & 54.8 & 52.5 & 55.4 & 34.1 & 89.2 & 99.0 & 63.8 & \textbf{61.3} & $+0.1$ \\
\rowcolor{black!10} \textbf{EmbedKV} & \textbf{1} & \textbf{16$\times$} & 43.7 & 54.4 & 50.1 & 56.3 & 34.1 & 88.5 & 99.0 & 63.6 & \textbf{61.2} & $0.0$ \\
\addlinespace[2pt]
KVTC & 0.52 & 31$\times$ & 42.0 & 54.2 & 49.2 & 56.8 & 30.6 & 87.3 & 100 & 62.4 & 60.3 & $-0.9$ \\
KVTC & 0.91 & 18$\times$ & 43.0 & 54.2 & 50.5 & 54.7 & 33.8 & 89.6 & 99.0 & 61.6 & 60.8 & $-0.4$ \\
CacheGen & 1.31 & 12$\times$ & 30.4 & 47.2 & 22.0 & 45.6 & 32.4 & 80.2 & 80.7 & 41.2 & 47.5 & $-13.7$ \\
CacheGen & 1.87 & 8.6$\times$ & 43.0 & 53.6 & 44.7 & 52.5 & 34.0 & 86.8 & 99.0 & 55.7 & 58.7 & $-2.5$ \\
KVCodec & 1.64 & 9.8$\times$ & 32.3 & 46.1 & 26.1 & 46.0 & 30.2 & 74.2 & 95.7 & 50.4 & 50.1 & $-11.1$ \\
KVCodec & 2.53 & 6.3$\times$ & 41.4 & 54.8 & 47.1 & 57.2 & 34.4 & 87.4 & 100 & 61.5 & 60.5 & $-0.7$ \\
KIVI-2 & 3.00 & 5.3$\times$ & 40.6 & 51.5 & 41.8 & 57.6 & 35.5 & 87.0 & 99.0 & 58.4 & 58.9 & $-2.3$ \\
KIVI-3 & 4.00 & 4$\times$ & 42.5 & 52.8 & 50.1 & 56.0 & 35.1 & 87.5 & 99.0 & 63.0 & 60.8 & $-0.4$ \\
\bottomrule
\multicolumn{13}{l}{\footnotesize Rates count the whole cache and, for KVTC, include the uncompressed 128-token window (average over tasks). $\Delta$: average minus BF16.} \\
\multicolumn{13}{l}{\footnotesize $^\dagger$With per-channel normalization (Section~\ref{sec:setup}). MF-en: MultiFieldQA-en. PRe: PassageRetrieval-en. KIVI-$b$: $b$-bit quantization.}
\end{tabular}
\end{table*}
Fig.~\ref{fig:rd} plots the average score on LB-8 against the rate, and Table~\ref{tab:main} lists the per-task scores at selected rates. One embedded stream per context produces the whole curve of EmbedKV. At 1 and 2\,bpe it scores 60.2 and 60.3 on Qwen (BF16: 60.2) and 61.2 and 61.3 on Llama (BF16: 61.2). It keeps 95\% of the BF16 score at 0.24\,bpe (Qwen) and 0.13\,bpe (Llama), or 67--123$\times$ compression, and is statistically indistinguishable from BF16 (paired bootstrap, 95\%) from 0.5\,bpe on Qwen and from 0.25\,bpe on Llama. At 0.125\,bpe (128$\times$) it scores 50.4 and 57.7. The curves of KVTC with its window, CacheGen, KVCodec and KIVI in Fig.~\ref{fig:rd} start at 0.51, 1.05, 1.6 and 3\,bpe.

\emph{KVTC.} KVTC is the strongest baseline and shares the cross-layer KLT with EmbedKV. Its window sets a floor on its rate, 0.16\,bpe on the task with the longest contexts and 0.88\,bpe on the one with the shortest. On Qwen it scores 57.9, 58.8 and 59.8 at 0.51, 0.64 and 0.89\,bpe on average, and on Llama 60.3, 60.9 and 60.8 at 0.52, 0.65 and 0.91\,bpe. At half the rate of KVTC's lowest point (0.25\,bpe), EmbedKV scores 57.5 and 60.9, 0.4 points below that point on Qwen and 0.6 above it on Llama. At 0.50\,bpe, EmbedKV scores 1.8 points above KVTC at 0.51\,bpe on Qwen and 1.0 point above KVTC at 0.52\,bpe on Llama (both significant in the paired bootstrap), and is not below any KVTC point at a lower or equal rate. Without the window, KVTC drops to 51.0 and 54.6 at 0.26 and 0.53\,bpe on Qwen and to 56.6 and 58.9 on Llama. EmbedKV protects the end of the prompt with its recency bands (Section~\ref{sec:weights}), which are part of the embedded stream.

\emph{Low-precision, entropy-coded and standard coders.} CacheGen at 3.03\,bpe on Qwen (58.8) and at 1.87\,bpe on Llama (58.7) is below EmbedKV at 0.5 and 0.25\,bpe (59.7 and 60.9), and KIVI-2 at 3\,bpe is below our 0.5\,bpe stream on both models. Our KVCodec implementation with lossless x265 scores 58.8 and 60.5 at 2.53\,bpe. JPEG\,2000 applied to the cache images (LB-6/50) reaches 52.1 (Qwen) and 57.4 (Llama) at 1.33\,bpe and 61.1 and 62.5 at 2.33\,bpe, and needs 4.1 and 3.2\,bpe to come within one point of BF16. EmbedKV scores 63.0 and 63.8 at 0.5\,bpe on the same samples (BF16: 63.8 and 63.7). The channel axis has no spatial order for its wavelet, and its MSE criterion treats all layers alike.

\emph{Bj{\o}ntegaard metrics.} Table~\ref{tab:bd} summarizes the curves as in video coding. The Bj{\o}ntegaard delta rate (BD-rate) is the average log-rate difference at equal score over the overlapping score range (piecewise-cubic interpolation of each curve's upper envelope). The table also lists the rate that reaches 95\% of the BF16 score. EmbedKV needs 91--95\% less rate than CacheGen, KIVI and KVCodec and 46--62\% less than KVTC.

\subsection{Rate--Accuracy on Visual Tokens}\label{sec:vlm}
\begin{figure*}[t]
\centering
\includegraphics[width=0.88\textwidth]{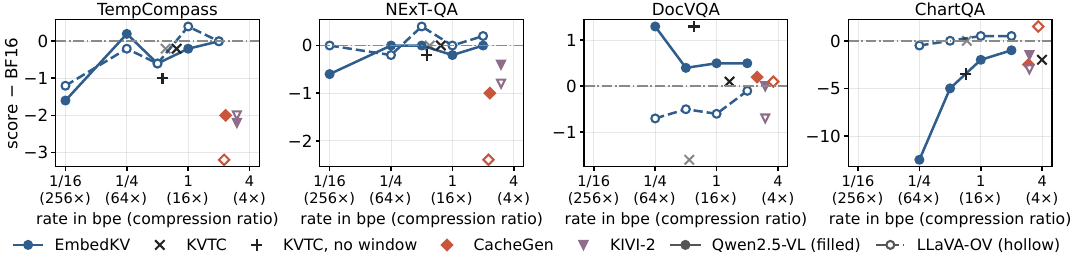}
\caption{Visual question answering score minus the BF16 score versus rate for Qwen2.5-VL-7B (filled markers, solid lines) and LLaVA-OneVision-7B (hollow markers, dashed lines). The EmbedKV curves are prefixes of one stream. Data of Table~\ref{tab:vlm} and Section~\ref{sec:vlm}.}
\label{fig:vlm}
\end{figure*}

\begin{table*}[t]
\centering
\caption{Visual question answering accuracy with two VLMs (ANLS for DocVQA). The shaded EmbedKV columns are prefixes of one stream, with the temporal DCT on video and the 2-D DCT on images. Baseline entries give score @ bpe.}
\label{tab:vlm}
\setlength{\tabcolsep}{4pt}
\footnotesize
\begin{tabular}{llc>{\columncolor{black!10}}c>{\columncolor{black!10}}c>{\columncolor{black!10}}c>{\columncolor{black!10}}ccccc}
\toprule
& & & \multicolumn{4}{c}{EmbedKV (bpe)} & KVTC & KVTC, no window & CacheGen$^\dagger$ & KIVI-2 \\
Model & Dataset & BF16 & 0.25\,(64$\times$) & 0.5\,(32$\times$) & 1\,(16$\times$) & 2\,(8$\times$) & (default window) & & & (3\,bpe) \\
\midrule
\multirow{4}{*}{Qwen2.5-VL-7B} & TempCompass & 74.4 & 74.6 & 73.8 & 74.2 & 74.4 & 74.2 @ 0.77 & 73.4 @ 0.56 & 72.4 @ 2.33 & 72.2 \\
& NExT-QA & 79.6 & 79.6 & 79.6 & 79.4 & 79.6 & 79.6 @ 0.77 & 79.4 @ 0.56 & 78.6 @ 2.33 & 79.2 \\
& DocVQA & 96.5 & 97.8 & 96.9 & 97.0 & 97.0 & 96.6 @ 1.34 & 97.8 @ 0.60 & 96.7 @ 2.50 & 96.5 \\
& ChartQA & 86.0 & 73.5 & 81.0 & 84.0 & 85.0 & 84.0 @ 3.98 & 82.5 @ 0.71 & 83.5 @ 2.94 & 84.5 \\
\midrule
\multirow{4}{*}{LLaVA-OV-7B} & TempCompass & 66.0 & 65.8 & 65.4 & 66.4 & 66.0 & 65.8 @ 0.60 & -- & 62.8 @ 2.25 & 64.0 \\
& NExT-QA & 79.0 & 78.8 & 79.4 & 79.0 & 79.2 & 79.0 @ 0.60 & -- & 76.6 @ 2.26 & 78.2 \\
& DocVQA & 90.7 & 90.0 & 90.2 & 90.1 & 90.6 & 89.1 @ 0.54 & -- & 90.8 @ 3.60 & 90.0 \\
& ChartQA & 81.5 & 81.0 & 81.5 & 82.0 & 82.0 & 81.5 @ 0.73 & -- & 83.0 @ 3.67 & 78.5 \\
\bottomrule
\multicolumn{11}{l}{\footnotesize $^\dagger$Native configuration on video. With per-channel normalization on images. --: not evaluated.}
\end{tabular}
\end{table*}
We run the same comparison on the caches of video and image contexts. Table~\ref{tab:vlm} lists the scores and Fig.~\ref{fig:vlm} plots them against the rate. On seven of the eight model--dataset pairs, the 0.25\,bpe prefix (64$\times$) is within one point of BF16 or above it. The exception is ChartQA with Qwen2.5-VL, where reading values off a chart needs 1\,bpe to come within two points of BF16. On a visual context the recency bands cover the text that follows the visual tokens, which is the question. Their calibrated weight is 4.5--18 on Qwen2.5-VL and 9--31 on LLaVA-OneVision, and they raise the 0.25\,bpe score of Qwen2.5-VL from 66.5 to 73.5 on ChartQA and from 71.8 to 74.6 on TempCompass. CacheGen, with its native bins on video and per-channel normalization on images, operates at 2.3--3.7\,bpe and collapses on LLaVA-OneVision below 2\,bpe. KIVI-2 at 3\,bpe loses up to 3 points.

\emph{KVTC.} On video, KVTC with its window is on par with EmbedKV at equal rate. On images, the contexts are short (one image and a question), so the window brings the total rate to 1.34\,bpe on DocVQA and 3.98\,bpe on ChartQA with Qwen2.5-VL at the lowest target. Without the window, KVTC scores 82.5 at 0.71\,bpe on ChartQA, and EmbedKV scores 81.0 and 84.0 at 0.5 and 1\,bpe on the same questions.

\emph{Long video.} With 128 frames of NExT-QA (150 questions, 16.4k tokens), EmbedKV scores 82.7, 83.3 and 83.3 at 0.25, 0.5 and 1\,bpe (BF16: 82.7), and KVTC 82.7 at 0.38 and 0.63\,bpe. At 0.0625\,bpe (256$\times$), Qwen2.5-VL scores 72.8 on TempCompass, 79.0 on NExT-QA and 84.0 on the 128-frame set (BF16: 74.4, 79.6 and 82.7), and LLaVA-OneVision 64.8 and 79.0 (BF16: 66.0 and 79.0).

\emph{Calibration across datasets.} With the KLT and the sensitivities calibrated on eight questions of the other dataset of the same modality, Qwen2.5-VL scores 71.3, 73.3 and 73.0 on TempCompass at 0.5, 1 and 2\,bpe, 78.3, 79.0 and 79.7 on NExT-QA (300 each), 96.9, 95.6 and 97.1 on DocVQA and 79.0, 85.0 and 85.0 on ChartQA (200 each), within 1.4 points of the own-dataset calibration on the same questions from 1\,bpe and 2.3 points below it on TempCompass at 0.5\,bpe.

\subsection{Shared Prefix: Question Outside the Cache}\label{sec:shared}
When one stored context serves many questions, the question is not part of the cache. We cache only the shared prefix and prefill the question on the decoded cache at request time.

\emph{Text (suffix recomputation).} We recompute the last 256 tokens of every prompt, which hold the question or the end of the input, from the decoded cache (LB-8/50). EmbedKV scores 57.1, 59.3 and 59.8 at 0.25, 0.5 and 1\,bpe on Qwen (BF16 with the same recomputation: 60.8) and 61.7, 62.3 and 61.9 on Llama (61.7). KVTC scores 54.3, 58.2 and 59.8 at 0.53, 0.65 and 0.91\,bpe on Qwen and 58.3, 60.4 and 61.2 at 0.54, 0.67 and 0.93\,bpe on Llama. EmbedKV at 0.5\,bpe is within 0.5 points of KVTC at 0.9\,bpe on Qwen and above it on Llama. The recency bands protect the end of the cached prefix, which in this setting no longer holds the question. Without them EmbedKV scores 58.3, 59.3, 59.8 and 61.6, 62.4, 61.6, 1.2 points higher on Qwen at 0.25\,bpe and within 0.3 points of the codec with bands at the other rates.

\emph{Visual tokens.} Only the visual prefix is cached, and the recency bands are switched off. KVTC is run with its default window and without a window. On Qwen2.5-VL, EmbedKV scores 71.0, 72.6 and 74.0 on TempCompass at 0.125, 0.25 and 0.5\,bpe (BF16: 74.4), 79.6 on NExT-QA from 0.125\,bpe (79.6), 96.3 on DocVQA at 0.25\,bpe (96.5), and 70.0, 80.0 and 83.5 on ChartQA at 0.27, 0.5 and 1\,bpe (85.5 in this setting). KVTC with its default window takes 0.65\,bpe on video at its lowest target (72.0 and 81.8), 1.35\,bpe on DocVQA (96.0) and 4.2\,bpe on ChartQA (84.5), 2.6--5.4$\times$ the rate of EmbedKV at comparable accuracy. Without a window it reaches 71.2 and 72.8 on TempCompass at 0.15 and 0.29\,bpe, 96.7 on DocVQA at 0.32\,bpe, and 82.0 and 85.5 on ChartQA at 0.42 and 0.72\,bpe. At equal rate the two codecs are on par, with KVTC ahead on ChartQA. On LLaVA-OneVision every method stays within 2 points of BF16 from 0.125\,bpe.

\subsection{Generalization}\label{sec:general}
\emph{CacheGen's native configuration.} We run CacheGen unmodified on Mistral-7B-Instruct-v0.2 with its three native quantization levels, on the samples of LB-8. In this setting CacheGen scores 47.2 at 1.95\,bpe (BF16 49.5, Table~\ref{tab:mistral}). EmbedKV, calibrated for Mistral in the same way as for the other models, is within one point of BF16 from 1\,bpe and at 0.5\,bpe it scores 47.9, above CacheGen's level 1. KVTC needs 0.84\,bpe for that score (48.0). The configuration transferred to Llama loses a similar amount (58.7 at 1.87\,bpe, BF16: 61.2).
\begin{table}[t]
\centering
\caption{Average LongBench score on Mistral-7B-Instruct-v0.2 with CacheGen's native configuration (LB-8).}
\label{tab:mistral}
\setlength{\tabcolsep}{3pt}\footnotesize
\begin{tabular}{lrc@{\hskip 10pt}lrc}
\toprule
Method & bpe & Avg. & Method & bpe & Avg. \\
\midrule
BF16 & 16 & 49.5 & KVTC & 0.46 & 42.9 \\
\cellcolor{black!10}\textbf{EmbedKV} & \cellcolor{black!10}\textbf{0.25} & \cellcolor{black!10}\textbf{45.2} & KVTC & 0.58 & 44.6 \\
\cellcolor{black!10}\textbf{EmbedKV} & \cellcolor{black!10}\textbf{0.5} & \cellcolor{black!10}\textbf{47.9} & KVTC & 0.84 & 48.0 \\
\cellcolor{black!10}\textbf{EmbedKV} & \cellcolor{black!10}\textbf{1} & \cellcolor{black!10}\textbf{49.0} & KVTC & 1.37 & 47.1 \\
\cellcolor{black!10}\textbf{EmbedKV} & \cellcolor{black!10}\textbf{2} & \cellcolor{black!10}\textbf{49.7} & CacheGen L1 & 1.95 & 47.2 \\
EmbedKV, per-layer KLT & 0.5 & 38.9 & CacheGen L2 & 2.46 & 47.9 \\
EmbedKV, per-layer KLT & 1 & 46.0 & CacheGen L3 & 3.30 & 49.8 \\
EmbedKV, per-layer KLT & 2 & 48.6 & KIVI-2 & 3.00 & 47.4 \\
\bottomrule
\end{tabular}
\end{table}

\emph{Larger model.} On Qwen2.5-14B-Instruct (LB-6/50), EmbedKV scores 63.5, 65.5, 65.6 and 65.9 at 0.25, 0.5, 1 and 2\,bpe (BF16: 66.4). Without the recency bands it scores 59.8 and 64.2 at 0.5 and 1\,bpe, KVTC scores 63.8, 64.0 and 64.9 at 0.49, 0.62 and 0.87\,bpe, and KIVI-2 scores 60.9 at 3\,bpe. CacheGen (with per-channel normalization) completed 204 of the 300 samples and needs 2.29\,bpe for 62.3 on them (BF16: 66.3, EmbedKV: 64.3 and 66.4 at 0.25 and 0.5\,bpe).

\emph{Further tasks.} On four further LongBench tasks (NarrativeQA, MuSiQue, QMSum and MultiNews, 50 samples each), EmbedKV at 0.5\,bpe scores 26.0 on Qwen and 27.5 on Llama. BF16 scores 25.6 and 27.1, and KVTC 25.0 and 27.1 at 0.65\,bpe on the same samples.

\emph{Contexts up to 128k tokens.} With contexts of up to 64k tokens (NarrativeQA on Llama), EmbedKV scores 31.5, 30.8 and 30.6 at 0.25, 0.5 and 1\,bpe (BF16: 30.7). For longer contexts we use Llama-3.1-8B (128k context window) and three RULER-style variants~\cite{hsieh2024ruler} with haystacks of 32k, 64k, 96k and 128k tokens and six depths, 24 cases each. The variants are a single needle, a needle among three distractor needles with other keys (multi-key), and one key with four values that must all be returned (multi-value, scored by the fraction of values found). Calibration is unchanged (contexts of at most 31.5k tokens). With BF16 the model scores 100, 100 and 89.6. EmbedKV finds every single and multi-key needle at 0.5, 1 and 2\,bpe and scores 88.5, 86.5 and 89.6 on multi-value (one, three and no values fewer than BF16 out of 96). KIVI-2 scores 100, 100 and 85.4 at 3\,bpe. Our invocation of the released CacheGen decoder failed at all four context lengths.

\subsection{Fidelity Beyond Task Averages}\label{sec:fidelity}\label{sec:kl}\label{sec:niah}
\begin{figure}[t]
\centering
\includegraphics[width=0.8\columnwidth]{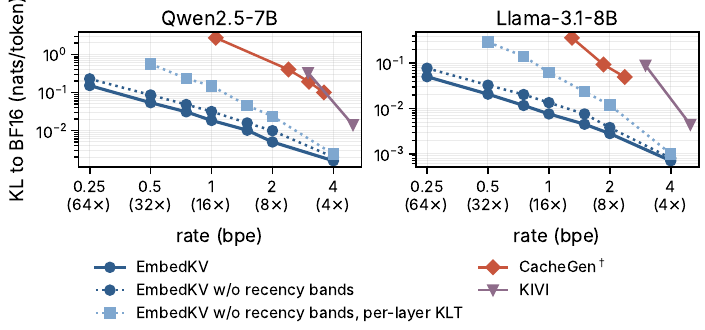}
\caption{KL divergence between next-token distributions with the reconstructed and the BF16 cache versus rate (6 tasks $\times$ 20 samples, 32 teacher-forced tokens each). $^\dagger$With per-channel normalization on Qwen2.5-7B.}
\label{fig:kl}
\end{figure}

\emph{Rate--distortion in the output space.} Task scores are coarse and can hide a loss of exact retrieval. As a continuous distortion measure we use the KL divergence between the next-token distributions of the model with the reconstructed cache and with the BF16 cache. It is averaged over the first 32 tokens of the BF16 greedy answer, which is fed to both models (teacher forcing), on 20 samples of each of the six test tasks. Fig.~\ref{fig:kl} shows the resulting rate--distortion curves. The KL of EmbedKV falls smoothly over the whole range, from 0.15 (Qwen) and 0.05 nats (Llama) at 0.25\,bpe to $10^{-3}$ at 4\,bpe. The recency bands lower the KL by 26--50\% up to 2\,bpe, and the cross-layer transform lowers that of the per-layer transform a further 6.5$\times$ (Qwen) and 9$\times$ (Llama) at 0.5\,bpe and 2.4--5$\times$ at 1--2\,bpe. CacheGen needs 2.4--3.2\,bpe and KIVI more than 3\,bpe for the KL that EmbedKV has at 0.25\,bpe.

\begin{figure}[t]
\centering
\includegraphics[width=0.74\columnwidth]{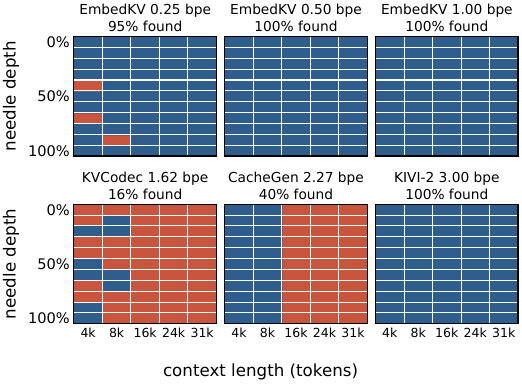}
\caption{Needle-in-a-haystack retrieval with Qwen2.5-7B over context length and needle depth. Blue cells are retrieved needles and red cells are misses. EmbedKV retrieves every needle from 0.5\,bpe.}
\label{fig:niah}
\end{figure}

\emph{Needle in a haystack.} We insert a sentence with a random 7-digit number at 11 depths into GovReport documents of 4k to 31k tokens and ask for the number. Fig.~\ref{fig:niah} shows the 55 cases for Qwen2.5-7B. BF16, KIVI-2 and KVCodec at 2.5\,bpe find every needle. EmbedKV finds 55 of 55 needles at 0.5, 1 and 2\,bpe and 52 of 55 at 0.25\,bpe. The three misses are in contexts of 4k and 8k tokens, where the recency bands take the largest share of a small budget (without them all 55 are found at 0.25\,bpe). CacheGen at 2.27\,bpe and KVCodec at 1.62\,bpe fail on almost all contexts of 16k tokens or more.

\subsection{GPU Decoding and Modeled TTFT}\label{sec:latency}
The rates above are those of the probability model. Here we produce the bitstreams with the GPU rANS coder, decode them, measure sizes and times on one idle B200 GPU for contexts of 4k to 31.5k tokens, and model the time to first token (TTFT). From the complete segments of a prefix, the decoder recovers the same coefficient indices as the simulation at that rate. The streams use rANS lanes of 2048 elements and are 4\% larger than the model rate (lane lengths and state flushes). With lanes of 8192 elements the overhead is 1\% and entropy decoding takes 0.07--0.11\,s instead of 0.02--0.05\,s on Qwen. We model the TTFT of a request that reuses a stored context on the receiver as
\begin{equation}
\mathrm{TTFT}=\frac{N_{\mathrm{bits}}}{B}+t_{\mathrm{dec}}+t_{\mathrm{step}},
\end{equation}
with bandwidth $B$, measured decoding time $t_{\mathrm{dec}}$ and time $t_{\mathrm{step}}$ of one decoding step on the restored cache. Recomputation costs $t_{\mathrm{prefill}}+t_{\mathrm{step}}$. Transmission and decoding do not overlap.

\begin{table}[t]
\centering
\caption{Stream size, measured decoding time and modeled TTFT for a 31.5k-token context on one B200 GPU. EmbedKV rows give the target rate, bpe and MB the serialized stream.}
\label{tab:latency}
\setlength{\tabcolsep}{3pt}
\footnotesize
\begin{tabular}{llrrrrrr}
\toprule
 & & & & & \multicolumn{3}{c}{TTFT (s) at Gbit/s} \\
\cmidrule(l){6-8}
 & Method & bpe & MB & $t_{\mathrm{dec}}$ (s) & 1 & 10 & 100 \\
\midrule
\multirow{9}{*}{\rotatebox{90}{Qwen2.5-7B}}
 & Recompute & -- & -- & -- & \multicolumn{3}{c}{0.96} \\
 & BF16 & 16 & 1808 & 0 & 14.47 & 1.46 & 0.15 \\
 & KIVI-2 & 3.00 & 339 & 0.03 & 2.75 & 0.31 & 0.06 \\
 & CacheGen L2 & 2.23 & 252 & 0.18 & 2.21 & 0.39 & 0.21 \\
 & KVTC & 0.21 & 24 & 0.02 & 0.22 & 0.05 & 0.03 \\
 & KVTC & 0.66 & 75 & 0.05 & 0.66 & 0.12 & 0.06 \\
 & \cellcolor{black!10}EmbedKV 0.25 & \cellcolor{black!10}0.26 & \cellcolor{black!10}29 & \cellcolor{black!10}0.03 & \cellcolor{black!10}0.27 & \cellcolor{black!10}0.06 & \cellcolor{black!10}0.04 \\
 & \cellcolor{black!10}EmbedKV 0.5 & \cellcolor{black!10}0.52 & \cellcolor{black!10}59 & \cellcolor{black!10}0.03 & \cellcolor{black!10}0.51 & \cellcolor{black!10}0.09 & \cellcolor{black!10}0.05 \\
 & \cellcolor{black!10}EmbedKV 1 & \cellcolor{black!10}1.04 & \cellcolor{black!10}118 & \cellcolor{black!10}0.04 & \cellcolor{black!10}0.99 & \cellcolor{black!10}0.15 & \cellcolor{black!10}0.06 \\
\midrule
\multirow{9}{*}{\rotatebox{90}{Llama-3.1-8B}}
 & Recompute & -- & -- & -- & \multicolumn{3}{c}{1.18} \\
 & BF16 & 16 & 4133 & 0 & 33.08 & 3.32 & 0.34 \\
 & KIVI-2 & 3.00 & 775 & 0.06 & 6.28 & 0.70 & 0.14 \\
 & CacheGen L2 & 2.30 & 593 & 0.23 & 4.99 & 0.72 & 0.29 \\
 & KVTC & 0.22 & 56 & 0.08 & 0.54 & 0.13 & 0.09 \\
 & KVTC & 0.66 & 170 & 0.21 & 1.58 & 0.36 & 0.24 \\
 & \cellcolor{black!10}EmbedKV 0.25 & \cellcolor{black!10}0.26 & \cellcolor{black!10}67 & \cellcolor{black!10}0.06 & \cellcolor{black!10}0.61 & \cellcolor{black!10}0.13 & \cellcolor{black!10}0.08 \\
 & \cellcolor{black!10}EmbedKV 0.5 & \cellcolor{black!10}0.52 & \cellcolor{black!10}135 & \cellcolor{black!10}0.08 & \cellcolor{black!10}1.17 & \cellcolor{black!10}0.20 & \cellcolor{black!10}0.11 \\
 & \cellcolor{black!10}EmbedKV 1 & \cellcolor{black!10}1.04 & \cellcolor{black!10}269 & \cellcolor{black!10}0.12 & \cellcolor{black!10}2.29 & \cellcolor{black!10}0.35 & \cellcolor{black!10}0.15 \\
\bottomrule
\end{tabular}
\end{table}
\begin{figure}[t]
\centering
\includegraphics[width=0.8\columnwidth]{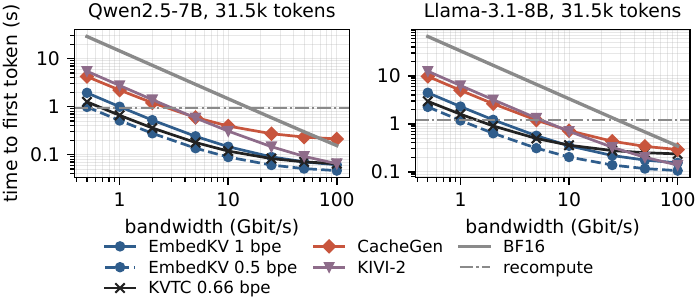}
\caption{Modeled time to first token versus link bandwidth for the 31.5k-token context of Table~\ref{tab:latency}. The dash-dotted line is recomputation.}
\label{fig:ttft}
\end{figure}

Table~\ref{tab:latency} lists the measurements for the longest context (a GovReport sample) and Fig.~\ref{fig:ttft} plots the TTFT against the bandwidth. On Qwen2.5-7B, the EmbedKV stream at 1\,bpe is 118\,MB, less than half of CacheGen's default level (252\,MB at 2.23\,bpe), and decodes in 0.04\,s (CacheGen: 0.18\,s). At 10\,Gbit/s the TTFT is 0.15\,s, compared with 0.39\,s for CacheGen and 0.96\,s for recomputation, and the 0.5\,bpe prefix, which scores within one point of BF16, loads in 0.09\,s. On Llama the TTFT at 10\,Gbit/s is 0.20\,s at 0.5\,bpe, 0.72\,s for CacheGen and 1.18\,s for recomputation. At 0.5\,bpe decoding takes 0.014, 0.017 and 0.022\,s for 4k, 8k and 16k tokens on Qwen and 0.030, 0.038 and 0.053\,s on Llama. Encoding takes 0.5\,s on Qwen and 1.2\,s on Llama, and KVTC encodes in 0.2--0.4\,s and 0.6--1.1\,s on the two models.

\emph{Decoder implementation.} The entropy decoder builds the probability table of each bit plane once and decodes the recency bands concurrently with the rest of the stream. The inverse KLT is the dominant cost. For Llama-3.1-8B, with $p=32768$ components, the product of the $S\times p$ coefficient matrix with the $p\times p$ basis takes 2.1\,s in single precision, longer than recomputing the prefill. We compute it in half precision on the GPU's tensor cores, and we apply it before the inverse token DCT, band by band, so that each band multiplies only the components that received bits, 12--15\% of the full product at 0.25\,bpe and 49--78\% at 1\,bpe. The result differs from the single-precision reconstruction by at most one BF16 rounding step and paired score differences are within $\pm0.4$ points at 0.5 and 1\,bpe (not significant).

\emph{KVTC.} KVTC's entropy stage is DEFLATE, which we run on the GPU with nvCOMP as in~\cite{kvtc} (2--20\,ms), and its inverse transform likewise multiplies only the components that received bits. Its decoding time grows from 0.02 to 0.13\,s on Qwen and from 0.08 to 0.84\,s on Llama from its lowest rate to 3.4\,bpe. That of EmbedKV grows from 0.02 to 0.07\,s and from 0.06 to 0.21\,s between 0.13 and 4.1\,bpe. On Qwen, KVTC decodes faster at its lowest rate (0.02\,s vs.\ 0.03\,s) and EmbedKV from 0.5\,bpe (0.04\,s vs.\ 0.05\,s at 0.66\,bpe, 0.05\,s vs.\ 0.07\,s at 1.25\,bpe). On Llama EmbedKV is faster at every rate and more than twice as fast from 0.5\,bpe.

\emph{Video.} For a 128-frame NExT-QA video on Qwen2.5-VL (16.4k tokens, 943\,MB in BF16), the same coder, applied after the temporal reordering of the tokens, produces real streams of 15, 31, 61 and 122\,MB at 0.25, 0.5, 1 and 2\,bpe that decode in 0.04--0.05\,s. Recomputing the cache takes 1.23\,s for the vision encoder and the prefill, not counting the decoding of the video file. The 0.5\,bpe stream loads in 0.29\,s at 1\,Gbit/s and in 0.07\,s at 10\,Gbit/s, 4$\times$ and 18$\times$ faster than recomputation.

\emph{Side information and memory.} At 1\,bpe, the sink tokens, the per-band scales and the segment headers take 0.005\,bpe for a 31.5k-token context (0.5\% of the stream), 0.013\,bpe for 11k tokens (1.3\%) and 0.036\,bpe for 4k tokens (3.6\%). The cross-layer basis is not part of the stream. It is computed offline and kept on the receiver, 0.8\,GB for Qwen and 4.3\,GB for Llama per tensor type, versus 29 and 134\,MB for the per-layer bases. The encoder peaks at about 13$\times$ and the decoder at about 5$\times$ the size of the BF16 cache (for the 31.5k-token context, 23 and 8\,GB on Qwen, 53 and 19\,GB on Llama), because all layers are processed in one batch.

\subsection{Embedded and Separate Encodings}\label{sec:embedded}
\emph{Cost of scalability.} An embedded stream restricts every unit to the power-of-two steps of the bit planes and pays an 18-bit header per segment. We compare it with a non-scalable coder that is re-run for each budget on the same coefficients, the same Laplacian model and the same side information, but may choose any step from a 4$\times$ finer grid ($2^{1/4}$ apart) and codes the quantization index directly. Steps are allocated by the same Lagrangian optimization. At equal weighted distortion, the embedded stream needs 2.7--3.9\% more bits at 0.5\,bpe and 1.9--3.2\% at 1, 2 and 4\,bpe (Qwen2.5-7B and Llama-3.1-8B, Qasper and HotpotQA contexts). Segment headers account for about 0.1\%, and the rest comes from the coarse step grid.

\emph{Fluctuating bandwidth.} We simulate loading a 31.5k-token Qwen context under a deadline of 0.5\,s on the TTFT, with the measured stream sizes and decoding times of Section~\ref{sec:latency}. The bandwidth follows a log-normal AR(1) process (coefficient of variation, CV, 0.5, lag-one correlation 0.95 in 5\,ms slots), with 2000 traces per mean bandwidth. With the embedded stream, the sender streams the RD-ordered segments and stops when the remaining time equals the decoding time plus one decoding step. The decoder uses the complete segments that have arrived. Scores are approximated by interpolating each method's rate--accuracy curve at the delivered rate. CacheGen instead stores every 1.5k-token chunk at each quantization level and, before sending a chunk, picks the highest level that fits the remaining time at the throughput measured on the previous chunk~\cite{cachegen}, with the mean bandwidth as the estimate for the first chunk. We apply this level switching, without CacheGen's fallback to recomputation, to CacheGen, to KVTC and to EmbedKV stored at fixed rates (0.13--4.1\,bpe). KVTC is stored at seven rates from 0.21 to 3.4\,bpe with its measured sizes (split evenly over the chunks, the window counted once), decoding times and scores. A controller without margin reserves the decoding time of the levels it sends, and a controller with margin reserves that of the highest stored level. Both are charged the decoding time of the levels they sent.

\begin{figure}[t]
\centering
\includegraphics[width=0.74\columnwidth]{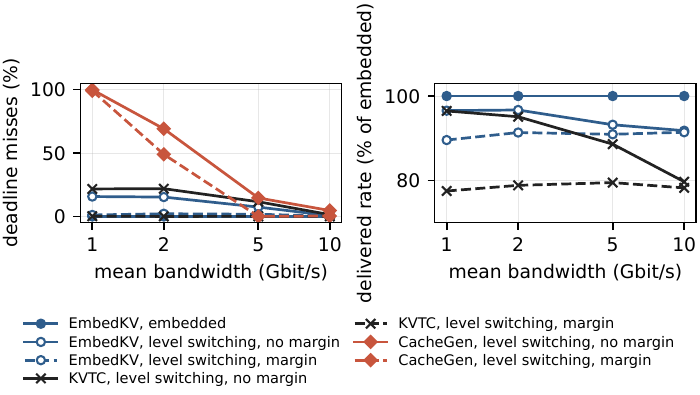}
\caption{Loading a 31.5k-token Qwen2.5-7B context under a 0.5\,s TTFT deadline and fluctuating bandwidth (log-normal AR(1), CV 0.5). Left: share of late requests. Right: delivered rate relative to the embedded stream. Solid lines switch levels without margin, dashed lines with margin.}
\label{fig:sim}
\end{figure}
In Fig.~\ref{fig:sim}, the embedded stream uses the link up to its stopping time, delivers 0.51, 1.00 and 2.40\,bpe at 1, 2 and 5\,Gbit/s, and misses no deadline. Without margin, level switching misses the deadline in 22\%, 22\% and 12\% of the requests with KVTC, 16\%, 15\% and 7\% with the EmbedKV levels and 100\%, 69\% and 15\% with CacheGen, because a past throughput estimate cannot anticipate a drop during the next chunk. With margin, KVTC misses at most 0.1\% and the EmbedKV levels at most 2.1\% of the deadlines, but they deliver 20--24\% and 9--12\% less rate than the embedded stream (KVTC: 0.39, 0.78 and 1.91\,bpe). The interpolated scores of these policies differ by at most 0.5 points.

With other traces, level switching of KVTC without margin misses 8--16\% of the deadlines at a CV of 0.25 and 17--51\% at a CV of 1, and 16--30\% and 7--14\% at lag-one correlations of 0.8 and 0.99. The embedded stream misses none. The seven KVTC copies of this context take 1135\,MB. The embedded stream for every rate up to 4.1\,bpe takes 464\,MB.

\subsection{Ablations and Analysis}\label{sec:ablation}
\emph{Contribution of each component.} Adding the components one at a time at 0.5\,bpe on LB-8, a per-layer KLT with layer weights scores 35.4 (Qwen) and 34.7 (Llama). The cross-layer KLT raises this to 55.3 and 59.0. Before the recency bands are added, the token DCT adds 2.4 and 0.5 points (57.7 and 59.5), and the recency bands then add 2.0 and 1.8 points (59.7 and 61.3). In the full codec, replacing the cross-layer KLT by a per-layer KLT costs 10.8 and 7.3 points at 0.25\,bpe and 4.2 and 2.1 at 0.5\,bpe. With the recency bands, removing the token DCT costs 1.0 and 0.9 points on Qwen at 0.25 and 0.5\,bpe and 0.2 and 0.4 points on Llama. At 0.0625\,bpe the codec without it is 0.9 and 3.5 points higher. Without any KLT, with the token DCT applied to the stored keys and values under the same sensitivity weights and recency bands, the codec scores 35.8 and 43.8 at 0.25\,bpe on LB-8 and needs 2\,bpe to come within one point of the full codec (Fig.~\ref{fig:rd}). In BD-rate the cross-layer KLT saves 59\% and 67\% over the per-layer KLT and 78\% and 85\% over none. The recency bands save 39\% and 46\% of the rate (Table~\ref{tab:bd}).

\emph{Ablation table.} Table~\ref{tab:abl} removes or replaces one component of the full codec at a time (LB-8/50, paired with the full codec on the same samples). At 0.5 and 1\,bpe the full codec is within one point of BF16. Removing the KLT or the sink tokens lowers both models' scores significantly at these rates, and removing the recency bands at 0.5\,bpe. The differences are largest at 0.25\,bpe. The sink tokens cost about 0.002\,bpe on a 31.5k-token context, and without them Llama loses 36.7 points and Qwen 3.9. The recency bands are worth 5.5 points on Qwen and 3.2 on Llama. The probability model is worth 7.2 points on Qwen, the only significant difference of this variant, and 0.9 on Llama over fixed-length raw bit planes. At equal weighted distortion it saves 40--42\% of the bits from 0.125 to 1\,bpe and 38\% at 2\,bpe (40 contexts per model). Removing the token DCT costs 0.3 to 1.2 points (not significant), and removing the KLT costs 22.6 and 17.1 points at 0.25\,bpe. Replacing the token DCT by a Haar transform, or centroid by midpoint reconstruction, changes no score significantly.
\begin{table}[t]
\centering
\caption{Ablations of the full codec. Text: average score on LB-8/50. Vision: Qwen2.5-VL-7B on ChartQA (200 questions) and TempCompass (500). $^*$Significant difference to the full codec.}
\label{tab:abl}
\setlength{\tabcolsep}{3pt}
\begin{tabular}{lcccccc}
\toprule
& \multicolumn{3}{c}{Qwen2.5-7B} & \multicolumn{3}{c}{Llama-3.1-8B} \\
Variant (bpe) & 0.25 & 0.5 & 1 & 0.25 & 0.5 & 1 \\
\midrule
BF16 & \multicolumn{3}{c}{60.5} & \multicolumn{3}{c}{61.8} \\
Full codec & 58.2 & 59.9 & 60.4 & 61.1 & 61.9 & 61.8 \\
w/o recency bands & 52.7$^*$ & 57.2$^*$ & 59.5 & 57.9$^*$ & 59.3$^*$ & 61.4 \\
w/o sink tokens & 54.3$^*$ & 57.8$^*$ & 57.8$^*$ & 24.4$^*$ & 43.5$^*$ & 55.4$^*$ \\
w/o probability model & 51.0$^*$ & 58.8 & 59.8 & 60.2 & 61.8 & 61.9 \\
w/o token DCT & 57.0 & 58.9 & 60.1 & 60.3 & 61.2 & 61.2 \\
w/o KLT & 35.6$^*$ & 48.3$^*$ & 58.4$^*$ & 44.0$^*$ & 52.4$^*$ & 58.0$^*$ \\
Haar instead of DCT & 57.9 & 60.2 & 60.8 & 61.5 & 61.6 & 61.7 \\
Midpoint reconstruction & 58.5 & 59.8 & 60.5 & 61.4 & 61.5 & 61.4 \\
\midrule
& \multicolumn{3}{c}{ChartQA} & \multicolumn{3}{c}{TempCompass} \\
Qwen2.5-VL (bpe) & 0.25 & 0.5 & 1 & 0.25 & 0.5 & 1 \\
\midrule
BF16 & \multicolumn{3}{c}{86.0} & \multicolumn{3}{c}{74.4} \\
Full codec & 73.5 & 81.0 & 84.0 & 74.6 & 73.8 & 74.2 \\
w/o token DCT & 76.5 & 81.0 & 84.5 & 74.8 & 74.0 & 74.8 \\
w/o KLT & 0.0$^*$ & 66.0$^*$ & 79.5$^*$ & 73.8 & 74.4 & 74.4 \\
Token-order DCT & 65.0$^*$ & 79.0$^*$ & 84.5 & 74.0 & 74.2 & 74.6 \\
\bottomrule
\end{tabular}
\end{table}

\emph{Recency bands.} On LB-8, EmbedKV without the bands scores 53.6 and 57.7 (Qwen) and 58.4 and 59.5 (Llama) at 0.25 and 0.5\,bpe, 3.9 and 2.0, and 2.5 and 1.8 points less than with them (all significant). The largest gain is on code completion, whose answer continues the last lines of the context (LCC at 0.25\,bpe: 49.5 with the bands and 40.0 without on Qwen, 63.8 and 45.0 on Llama). On LB-8/50 at 0.25\,bpe, $\gamma=\frac14$, $\frac12$ and 1 score 56.7, 58.2 and 56.1 on Qwen and 60.6, 61.1 and 61.5 on Llama, compared with 52.7 and 57.9 without the bands, and from 0.5\,bpe the three are within 0.7 points. With 10$\times$ more calibration noise, or with the band weights calibrated alone on two other tasks, the score changes by at most 0.9 points.

\emph{Transforms on visual tokens.} On ChartQA with Qwen2.5-VL, removing the token DCT changes no score significantly, and removing the KLT costs 73.5, 15.0 and 4.5 points at 0.25, 0.5 and 1\,bpe (Table~\ref{tab:abl}). On TempCompass all variants are within 0.8 points of the full codec at these rates, none of them significant. When a token DCT is used, its order matters at low rate. A DCT in raster token order scores 65.0, 79.0 and 84.5 on ChartQA, 8.5 and 2.0 points below the 2-D DCT at the two lowest rates. With the per-layer KLT, which leaves more redundancy to the token transform, the geometry matters more. At 0.5\,bpe the 2-D DCT keeps 94.7 (DocVQA) and 72.5 (ChartQA) where the token-order DCT keeps less than 7.

\emph{Calibration and rank of the basis.} The cross-layer basis has $p^2$ entries estimated from eight contexts, so we vary the calibration data and the rank (LB-8/50, paired bootstrap with the default as reference). With the basis and the sensitivities calibrated on two other tasks (MuSiQue and QMSum), the score changes by $-1.6$ and $-1.4$ points at 0.5 and 1\,bpe on Qwen (only the latter significant) and by $+1.1$ and $-0.2$ on Llama (not significant). Truncating the basis to its leading half costs 3.4--3.7 points on Qwen and 2.1--2.9 on Llama, and a quarter of the basis costs 5--13 points.

\emph{Coding gain.} Table~\ref{tab:cg} reports the transform coding gain, the ratio of the arithmetic to the geometric mean of the coefficient variances, relative to the cache as stored (post-RoPE keys, no transform) and averaged over all layers and twelve test contexts (two per task). The KLT is applied, as in the codec, to the de-rotated and mean-removed cache. The channel KLT gives 9.9--12.0\,dB for keys but only 2.3--2.7\,dB for values, whose channels are less correlated. The token DCT alone gives 5.4--5.5\,dB for keys and 1.3\,dB for values, but after the KLT it adds 1.3\,dB (keys) and 1.2\,dB (values). This fits the score change of at most 1.2 points without it at 0.25--1\,bpe.
\begin{table}[t]
\centering
\caption{Transform coding gain in dB over the cache as stored, averaged over layers and contexts.}
\label{tab:cg}
\begin{tabular}{lcccc}
\toprule
& \multicolumn{2}{c}{Qwen2.5-7B} & \multicolumn{2}{c}{Llama-3.1-8B} \\
Transform & K & V & K & V \\
\midrule
Token DCT (512) & 5.39 & 1.25 & 5.46 & 1.28 \\
Channel KLT & 9.85 & 2.30 & 11.98 & 2.72 \\
KLT $\times$ DCT & \textbf{11.17} & \textbf{3.46} & \textbf{13.29} & \textbf{3.88} \\
\bottomrule
\end{tabular}
\end{table}

\emph{Distortion weights.}\label{sec:weightexp}\label{sec:distortion} The attention-model distortion of Section~\ref{sec:weights}, which targets the attention-output error that ReadKV~\cite{readkv} also minimizes, predicts a layer's attention-output error. Over three contexts per model, with the last 64 tokens as queries, the correlation between the logarithms of the measured error and of the predicted distortion is 0.91 (Qwen) and 0.87 (Llama) for channel noise and 0.77 and 0.84 for the error of EmbedKV at 0.5--2\,bpe. Plain squared error gives 0.71, 0.60, 0.49 and 0.30.

Used as the codec's distortion, the attention model is no better than MSE on Qwen, because it ranks the layers wrongly. The measured sensitivity~\eqref{eq:sens} decreases with depth on Qwen2.5-7B. An error in the keys of the first layer costs about $10^{3}\times$ more KL per unit of squared error than one in the last layers, because it propagates through all later layers, whereas the attention-model weights increase with depth. Across the $2L$ tensors the two are negatively rank-correlated (Spearman $-0.40$ to $-0.55$), and the attention model puts 6.4$\times$ more weight on keys than on values, where we measure 0.2--0.8.

\begin{table}[t]
\centering
\caption{Score on Qwen2.5-7B / Llama-3.1-8B when EmbedKV codes an evicted cache (LB-6/50, $\rho$: kept fraction). Ratios refer to the KV payload. None: the same per-layer codec on the full cache.}
\label{tab:evict}
\setlength{\tabcolsep}{3pt}
\resizebox{\columnwidth}{!}{%
\begin{tabular}{llc>{\columncolor{black!10}}c>{\columncolor{black!10}}c>{\columncolor{black!10}}c}
\toprule
 & & Eviction only & \multicolumn{3}{c}{\cellcolor{black!10}Eviction + EmbedKV, further compression} \\
Eviction & $\rho$ & (BF16) & 4$\times$ ($R=4$) & 8$\times$ ($R=2$) & 16$\times$ ($R=1$) \\
\midrule
None & 1 & 63.8/63.7 & 63.7/63.2 & 63.5/64.2 & 59.2/61.8 \\
\midrule
\multirow{3}{*}{SnapKV} & 0.5 & 63.2/64.1 & 63.2/64.0 & 60.7/62.4 & 53.8/49.2 \\
 & 0.25 & 61.9/64.5 & 61.0/63.9 & 59.7/62.2 & 51.0/47.6 \\
 & 0.1 & 59.2/61.6 & 59.7/61.3 & 57.7/58.7 & 45.9/43.6 \\
\midrule
\multirow{3}{*}{PyramidKV} & 0.5 & 62.3/64.1 & 61.4/64.8 & 59.6/61.9 & 53.2/47.3 \\
 & 0.25 & 60.3/63.8 & 60.5/63.8 & 57.4/60.8 & 50.6/47.5 \\
 & 0.1 & 56.7/61.5 & 56.7/62.4 & 54.4/58.7 & 43.0/43.7 \\
\midrule
\multirow{3}{*}{StreamingLLM} & 0.5 & 52.7/58.6 & 52.1/58.5 & 52.6/58.3 & 48.3/54.5 \\
 & 0.25 & 48.7/58.7 & 47.6/58.5 & 47.5/57.2 & 39.8/53.6 \\
 & 0.1 & 41.6/55.6 & 40.3/55.7 & 37.4/54.4 & 29.8/45.9 \\
\bottomrule
\end{tabular}}
\end{table}

With the per-layer KLT, the weighting alone sets the relative cost of errors in different layers (six tasks $\times$ 20 samples, paired bootstrap with MSE weighting as reference). The attention-model weights lose 7.8 points on Qwen at 1\,bpe. The measured sensitivity used directly ($\gamma=1$) gains 3.3--4.8 points on Llama but loses 4.2 on Qwen at 1\,bpe, where it puts the rate on a few early tensors. The tempered weight $s^{1/2}$ is never below MSE and gains 12.7 and 6.8 points on Llama at 1 and 2\,bpe. With the cross-layer KLT, computed on the sensitivity-scaled channels, the same weighting gains 2.7 points over MSE on Llama at 0.5\,bpe and is neutral at the other rates.

\subsection{Combination with Token Eviction}\label{sec:evict}
Eviction and EmbedKV remove different redundancy, so we encode the cache that an eviction method keeps. Three methods keep a fraction $\rho\in\{0.5,0.25,0.1\}$ of the context tokens (always including the last 32): SnapKV~\cite{li2024snapkv} selects tokens per KV head by the pooled attention of the last 32 tokens. PyramidKV~\cite{cai2024pyramidkv} uses the same scores with a budget that decreases linearly with depth. StreamingLLM~\cite{xiao2024sink} keeps the first and the most recent tokens. SnapKV and PyramidKV keep different tokens in different heads and layers, so a transform across layers does not apply. For all three methods the kept tokens of each head are coded with the per-layer KLT, the token DCT and the sensitivity weights and truncated at $R\in\{1,2,4\}$\,bpe per kept element. The total rate, $\rho R$ plus the positions of the kept tokens, is given per element of the full cache. Table~\ref{tab:evict} reports the average score on LB-6/50.

An evicted cache in BF16 takes $16\rho$\,bpe. Coding it at $R=4$ makes it 4$\times$ smaller and changes the score of each eviction method by at most 1.3 points in either direction. SnapKV at $\rho=0.1$, for example, goes from 1.6 to 0.4\,bpe (10$\times$ to 40$\times$ compression) and scores 59.7 (Qwen) and 61.3 (Llama), where the evicted BF16 cache scores 59.2 and 61.6. At $R=2$ the evicted cache is 8$\times$ smaller and the codec costs 0.1--4.2 points. At $R=1$ it loses more on an evicted cache than on the full cache (9--18 instead of 2--5 points for SnapKV and PyramidKV), because the remaining tokens are less correlated and every error falls on a token the model attends to. At a total of about 0.5\,bpe, SnapKV with $\rho=0.25$ and $R=2$ scores 59.7 (Qwen) and 62.2 (Llama), compared with 43.5 and 50.7 for the same per-layer codec on the full cache and 63.0 and 63.8 for EmbedKV on the same samples. SnapKV and PyramidKV select tokens with the queries at the end of the prompt, which contain the question. A context stored before its question can only use a query-agnostic rule such as StreamingLLM, which loses much more (52.7 and 58.6 at $\rho=0.5$ in BF16).

\section{Conclusion}\label{sec:conclusion}
We have treated the loading of a reused KV cache as a scalable coding problem and built EmbedKV, an embedded transform codec for it, from the tools of image and video coding: a cross-layer decorrelating transform, a quantization matrix calibrated from the measured sensitivity of the model, embedded bit-plane coding and post-compression rate--distortion optimization. One encoding serves every rate by truncation. On two LLMs it keeps 95\% of the BF16 LongBench score at 0.13--0.24\,bpe. It needs more than 90\% less rate than CacheGen, KIVI and KVCodec and about half the rate of KVTC, the strongest non-scalable codec, whose uncompressed token window it replaces by calibrated recency bands. Scalability costs 2--4\% rate. On two VLMs the same stream compresses the caches of video and document images 64$\times$ at most one point below BF16 on seven of eight model--dataset pairs. The transform across the channels of all layers gives the largest gain among the transforms we tested and is also the main cost at the receiver: its inverse dominates the decoding time on models with many KV channels. Without the token DCT the text score moves by at most 1.2 points at 0.25--1\,bpe, and the chart and video scores do not change significantly. Future work is a cheaper structured cross-layer transform, a decoder that overlaps decoding with transmission, and rate control driven by the measured bandwidth.

\bibliographystyle{IEEEtran}
\newcommand{\BIBdecl}{\spaceskip=\fontdimen2\font plus \fontdimen3\font minus 1.8\fontdimen4\font\relax}
\let\origbibitem\bibitem
\renewcommand{\bibitem}[1]{\origbibitem{#1}\looseness=-1\relax}
\bibliography{references}

\begin{thebibliography}{10}
\providecommand{\url}[1]{#1}
\csname url@samestyle\endcsname
\providecommand{\newblock}{\relax}
\providecommand{\bibinfo}[2]{#2}
\providecommand{\BIBentrySTDinterwordspacing}{\spaceskip=0pt\relax}
\providecommand{\BIBentryALTinterwordstretchfactor}{4}
\providecommand{\BIBentryALTinterwordspacing}{\spaceskip=\fontdimen2\font plus
\BIBentryALTinterwordstretchfactor\fontdimen3\font minus
  \fontdimen4\font\relax}
\providecommand{\BIBforeignlanguage}[2]{{%
\expandafter\ifx\csname l@#1\endcsname\relax
\typeout{** WARNING: IEEEtran.bst: No hyphenation pattern has been}%
\typeout{** loaded for the language `#1'. Using the pattern for}%
\typeout{** the default language instead.}%
\else
\language=\csname l@#1\endcsname
\fi
#2}}
\providecommand{\BIBdecl}{\relax}
\BIBdecl

\bibitem{lewis2020rag}
P.~Lewis, E.~Perez, A.~Piktus, F.~Petroni, V.~Karpukhin, N.~Goyal,
  H.~K{\"u}ttler, M.~Lewis, W.-t. Yih, T.~Rockt{\"a}schel, S.~Riedel, and
  D.~Kiela, ``Retrieval-augmented generation for knowledge-intensive {NLP}
  tasks,'' in \emph{Adv. Neural Inf. Process. Syst. (NeurIPS)}, 2020.

\bibitem{gim2024promptcache}
I.~Gim, G.~Chen, S.-s. Lee, N.~Sarda, A.~Khandelwal, and L.~Zhong, ``Prompt
  cache: Modular attention reuse for low-latency inference,'' in \emph{Proc.
  Mach. Learn. Syst. (MLSys)}, 2024.

\bibitem{yao2025cacheblend}
J.~Yao, H.~Li, Y.~Liu, S.~Ray, Y.~Cheng, Q.~Zhang, K.~Du, S.~Lu, and J.~Jiang,
  ``{CacheBlend}: Fast large language model serving for {RAG} with cached
  knowledge fusion,'' in \emph{Proc. Eur. Conf. Comput. Syst. (EuroSys)}, 2025.

\bibitem{cachegen}
Y.~Liu, H.~Li, Y.~Cheng, S.~Ray, Y.~Huang, Q.~Zhang, K.~Du, J.~Yao, S.~Lu,
  G.~Ananthanarayanan, M.~Maire, H.~Hoffmann, A.~Holtzman, and J.~Jiang,
  ``{CacheGen}: {KV} cache compression and streaming for fast large language
  model serving,'' in \emph{Proc. ACM SIGCOMM}, 2024, pp. 38--56.

\bibitem{lmcache}
Y.~Liu, Y.~Cheng, J.~Yao, Y.~An, X.~Chen, S.~Feng, Y.~Huang, S.~Shen, R.~Zhang,
  K.~Du, and J.~Jiang, ``{LMCache}: An efficient {KV} cache layer for
  enterprise-scale {LLM} inference,'' arXiv:2510.09665v2, 2025.

\bibitem{kivi}
Z.~Liu, J.~Yuan, H.~Jin, S.~Zhong, Z.~Xu, V.~Braverman, B.~Chen, and X.~Hu,
  ``{KIVI}: A tuning-free asymmetric 2bit quantization for {KV} cache,'' in
  \emph{Proc. Int. Conf. Mach. Learn. (ICML)}, vol. 235, 2024, pp.
  32\,332--32\,344.

\bibitem{hooper2024kvquant}
C.~Hooper, S.~Kim, H.~Mohammadzadeh, M.~W. Mahoney, Y.~S. Shao, K.~Keutzer, and
  A.~Gholami, ``{KVQuant}: Towards 10 million context length {LLM} inference
  with {KV} cache quantization,'' in \emph{Adv. Neural Inf. Process. Syst.
  (NeurIPS)}, 2024.

\bibitem{taubman2002jpeg2000}
D.~S. Taubman and M.~W. Marcellin, \emph{{JPEG2000}: Image Compression
  Fundamentals, Standards and Practice}.\hskip 1em plus 0.5em minus 0.4em\relax
  Kluwer Academic Publishers, 2002.

\bibitem{schwarz2007svc}
H.~Schwarz, D.~Marpe, and T.~Wiegand, ``Overview of the scalable video coding
  extension of the {H.264/AVC} standard,'' \emph{IEEE Trans. Circuits Syst.
  Video Technol.}, vol.~17, no.~9, pp. 1103--1120, 2007.

\bibitem{li2001fgs}
W.~Li, ``Overview of fine granularity scalability in {MPEG-4} video standard,''
  \emph{IEEE Trans. Circuits Syst. Video Technol.}, vol.~11, no.~3, pp.
  301--317, 2001.

\bibitem{kvtc}
K.~Staniszewski and A.~{\L}a{\'n}cucki, ``{KV} cache transform coding for
  compact storage in {LLM} inference,'' in \emph{Proc. Int. Conf. Learn.
  Represent. (ICLR)}, 2026.

\bibitem{kvcodec}
L.~Mi, W.~Wang, J.~Chen, T.~Cao, H.~Dai, and Y.~Liu, ``Efficient remote {KV}
  cache reuse with {GPU}-native video codec,'' in \emph{Proc. ACM SIGCOMM},
  2026.

\bibitem{duda2013ans}
J.~Duda, K.~Tahboub, N.~J. Gadgil, and E.~J. Delp, ``The use of asymmetric
  numeral systems as an accurate replacement for {Huffman} coding,'' in
  \emph{Picture Coding Symposium (PCS)}, 2015, pp. 65--69.

\bibitem{taubman2000ebcot}
D.~Taubman, ``High performance scalable image compression with {EBCOT},''
  \emph{IEEE Trans. Image Process.}, vol.~9, no.~7, pp. 1158--1170, 2000.

\bibitem{longbench}
Y.~Bai, X.~Lv, J.~Zhang, H.~Lyu, J.~Tang, Z.~Huang, Z.~Du, X.~Liu, A.~Zeng,
  L.~Hou, Y.~Dong, J.~Tang, and J.~Li, ``{LongBench}: A bilingual, multitask
  benchmark for long context understanding,'' in \emph{Proc. Annu. Meeting
  Assoc. Comput. Linguistics (ACL)}, 2024, pp. 3119--3137.

\bibitem{zhang2023h2o}
Z.~Zhang, Y.~Sheng, T.~Zhou, T.~Chen, L.~Zheng, R.~Cai, Z.~Song, Y.~Tian,
  C.~R{\'e}, C.~Barrett, Z.~Wang, and B.~Chen, ``{H$_2$O}: Heavy-hitter oracle
  for efficient generative inference of large language models,'' in \emph{Adv.
  Neural Inf. Process. Syst. (NeurIPS)}, 2023.

\bibitem{li2024snapkv}
Y.~Li, Y.~Huang, B.~Yang, B.~Venkitesh, A.~Locatelli, H.~Ye, T.~Cai, P.~Lewis,
  and D.~Chen, ``{SnapKV}: {LLM} knows what you are looking for before
  generation,'' in \emph{Adv. Neural Inf. Process. Syst. (NeurIPS)}, 2024.

\bibitem{cai2024pyramidkv}
Z.~Cai, Y.~Zhang, B.~Gao, Y.~Liu, Y.~Li, T.~Liu, K.~Lu, W.~Xiong, Y.~Dong,
  J.~Hu, and W.~Xiao, ``{PyramidKV}: Dynamic {KV} cache compression based on
  pyramidal information funneling,'' in \emph{Proc. Conf. Lang. Model. (COLM)},
  2025.

\bibitem{xiao2024sink}
G.~Xiao, Y.~Tian, B.~Chen, S.~Han, and M.~Lewis, ``Efficient streaming language
  models with attention sinks,'' in \emph{Proc. Int. Conf. Learn. Represent.
  (ICLR)}, 2024.

\bibitem{chang2025palu}
C.-C. Chang, W.-C. Lin, C.-Y. Lin, C.-Y. Chen, Y.-F. Hu, P.-S. Wang, N.-C.
  Huang, L.~Ceze, M.~S. Abdelfattah, and K.-C. Wu, ``Palu: {KV}-cache
  compression with low-rank projection,'' in \emph{Proc. Int. Conf. Learn.
  Represent. (ICLR)}, 2025.

\bibitem{chen2024fastv}
L.~Chen, H.~Zhao, T.~Liu, S.~Bai, J.~Lin, C.~Zhou, and B.~Chang, ``An image is
  worth 1/2 tokens after layer 2: Plug-and-play inference acceleration for
  large vision-language models,'' in \emph{Proc. Eur. Conf. Comput. Vis.
  (ECCV)}, 2024.

\bibitem{freqkv}
J.~Kai, Y.~Wang, B.~Zeng, H.~Bai, B.~Jiang, Z.~He, and Z.~Lin, ``{FreqKV}:
  Key-value compression in frequency domain for context window extension,''
  arXiv:2505.00570, 2025.

\bibitem{tactkv}
C.~Qu, R.~Zhao, Y.~He, D.~Yang, Z.~Lu, J.~Zhu, T.~Yao, J.~Xiong, J.~Guo,
  Y.~Zhu, Y.~Yang, D.~Xu, B.~Landman, Y.~Tang, and Y.~Huo, ``{TACT-KV}:
  Tri-axis cosine transform for compressing volumetric {KV} caches in medical
  {VLMs},'' in \emph{Adv. Neural Inf. Process. Syst. (NeurIPS)}, 2026.

\bibitem{aatc}
H.~Laus, C.~M. Verdun, H.~Wang, F.~d.~P. Calmon, and F.~Krahmer, ``{KV} cache
  compression through the lens of transform coding,'' arXiv:2608.14191, 2026.

\bibitem{kvserve}
Z.~Liu, X.~Ma, D.~Luo, H.~Zhao, B.~Lu, W.~Huang, Y.~Gu, X.~Liu, Z.~Wei, J.~Liu,
  D.~Tao, and G.~Tan, ``{KVServe}: Service-aware {KV} cache compression for
  communication-efficient disaggregated {LLM} serving,'' arXiv:2605.13734,
  2026.

\bibitem{alignpred}
X.~Yang, J.~Zhang, Z.~Zuo, Y.~Chen, F.~Sun, C.~Xu, F.~Jin, and Z.~Tang,
  ``{AlignPred}: Error-controlled {KV} cache compression via alignment and
  predictive coding,'' arXiv:2610.17970, 2026.

\bibitem{sakura}
S.~Jie, D.~Sun, R.~Hong, Y.~Tian, H.~Zhang, and S.~Liu, ``{SAKURA}: Serving
  attention key-value state under rate adaptation for private image editing on
  phones,'' arXiv:2610.29733, 2026.

\bibitem{readkv}
S.~Bhandari, L.~Gretta, K.~Balasubramanian, and S.~Kasiviswanathan, ``Read what
  matters: Query-adaptive quantization for {KV} caches,'' arXiv:2610.11245,
  2026.

\bibitem{lynx}
W.~Han, G.~M. Yeung, M.~Barletta, W.~Toner, A.~Hoste, and A.~Barker, ``Lynx:
  Progressive speculative quantization for accelerating {KV} transfer in
  long-context inference,'' arXiv:2607.01831, 2026.

\bibitem{wiegand2003avc}
T.~Wiegand, G.~J. Sullivan, G.~Bj{\o}ntegaard, and A.~Luthra, ``Overview of the
  {H.264/AVC} video coding standard,'' \emph{IEEE Trans. Circuits Syst. Video
  Technol.}, vol.~13, no.~7, pp. 560--576, 2003.

\bibitem{sullivan2012hevc}
G.~J. Sullivan, J.-R. Ohm, W.-J. Han, and T.~Wiegand, ``Overview of the high
  efficiency video coding ({HEVC}) standard,'' \emph{IEEE Trans. Circuits Syst.
  Video Technol.}, vol.~22, no.~12, pp. 1649--1668, 2012.

\bibitem{bross2021vvc}
B.~Bross, Y.-K. Wang, Y.~Ye, S.~Liu, J.~Chen, G.~J. Sullivan, and J.-R. Ohm,
  ``Overview of the versatile video coding ({VVC}) standard and its
  applications,'' \emph{IEEE Trans. Circuits Syst. Video Technol.}, vol.~31,
  no.~10, pp. 3736--3764, 2021.

\bibitem{sullivan1998rdo}
G.~J. Sullivan and T.~Wiegand, ``Rate-distortion optimization for video
  compression,'' \emph{IEEE Signal Process. Mag.}, vol.~15, no.~6, pp. 74--90,
  1998.

\bibitem{ortega1998rd}
A.~Ortega and K.~Ramchandran, ``Rate-distortion methods for image and video
  compression,'' \emph{IEEE Signal Process. Mag.}, vol.~15, no.~6, pp. 23--50,
  1998.

\bibitem{shoham1988bitalloc}
Y.~Shoham and A.~Gersho, ``Efficient bit allocation for an arbitrary set of
  quantizers,'' \emph{IEEE Trans. Acoust., Speech, Signal Process.}, vol.~36,
  no.~9, pp. 1445--1453, 1988.

\bibitem{shapiro1993ezw}
J.~M. Shapiro, ``Embedded image coding using zerotrees of wavelet
  coefficients,'' \emph{IEEE Trans. Signal Process.}, vol.~41, no.~12, pp.
  3445--3462, 1993.

\bibitem{said1996spiht}
A.~Said and W.~A. Pearlman, ``A new, fast, and efficient image codec based on
  set partitioning in hierarchical trees,'' \emph{IEEE Trans. Circuits Syst.
  Video Technol.}, vol.~6, no.~3, pp. 243--250, 1996.

\bibitem{duan2020vcm}
L.~Duan, J.~Liu, W.~Yang, T.~Huang, and W.~Gao, ``Video coding for machines: A
  paradigm of collaborative compression and intelligent analytics,'' \emph{IEEE
  Trans. Image Process.}, vol.~29, pp. 8680--8695, 2020.

\bibitem{su2024rope}
J.~Su, M.~Ahmed, Y.~Lu, S.~Pan, W.~Bo, and Y.~Liu, ``{RoFormer}: Enhanced
  transformer with rotary position embedding,'' \emph{Neurocomputing}, vol.
  568, p. 127063, 2024.

\bibitem{ahmed1974dct}
N.~Ahmed, T.~Natarajan, and K.~R. Rao, ``Discrete cosine transform,''
  \emph{IEEE Trans. Comput.}, vol. C-23, no.~1, pp. 90--93, 1974.

\bibitem{witten1987arith}
I.~H. Witten, R.~M. Neal, and J.~G. Cleary, ``Arithmetic coding for data
  compression,'' \emph{Commun. ACM}, vol.~30, no.~6, pp. 520--540, 1987.

\bibitem{li2024llavaov}
B.~Li, Y.~Zhang, D.~Guo, R.~Zhang, F.~Li, H.~Zhang, K.~Zhang, P.~Zhang, Y.~Li,
  Z.~Liu, and C.~Li, ``{LLaVA-OneVision}: Easy visual task transfer,''
  \emph{Trans. Mach. Learn. Res.}, 2025.

\bibitem{liu2024tempcompass}
Y.~Liu, S.~Li, Y.~Liu, Y.~Wang, S.~Ren, L.~Li, S.~Chen, X.~Sun, and L.~Hou,
  ``{TempCompass}: Do video {LLMs} really understand videos?'' in
  \emph{Findings Assoc. Comput. Linguistics (ACL)}, 2024, pp. 8731--8772.

\bibitem{xiao2021nextqa}
J.~Xiao, X.~Shang, A.~Yao, and T.-S. Chua, ``{NExT-QA}: Next phase of
  question-answering to explaining temporal actions,'' in \emph{Proc. IEEE/CVF
  Conf. Comput. Vis. Pattern Recognit. (CVPR)}, 2021, pp. 9777--9786.

\bibitem{mathew2021docvqa}
M.~Mathew, D.~Karatzas, and C.~V. Jawahar, ``{DocVQA}: A dataset for {VQA} on
  document images,'' in \emph{Proc. IEEE/CVF Winter Conf. Appl. Comput. Vis.
  (WACV)}, 2021, pp. 2200--2209.

\bibitem{masry2022chartqa}
A.~Masry, D.~X. Long, J.~Q. Tan, S.~Joty, and E.~Hoque, ``{ChartQA}: A
  benchmark for question answering about charts with visual and logical
  reasoning,'' in \emph{Findings Assoc. Comput. Linguistics (ACL)}, 2022, pp.
  2263--2279.

\bibitem{hsieh2024ruler}
C.-P. Hsieh, S.~Sun, S.~Kriman, S.~Acharya, D.~Rekesh, F.~Jia, and B.~Ginsburg,
  ``{RULER}: What's the real context size of your long-context language
  models?'' in \emph{Proc. Conf. Lang. Model. (COLM)}, 2024.

\end{thebibliography}

\end{document}